\ifdefined\synctex
  \ifnum\synctex=0\relax
  \fi
\fi

\documentclass{article}

\usepackage{microtype}
\usepackage{graphicx}
\usepackage{subfigure}
\usepackage{booktabs} 
\usepackage{makecell}
\usepackage{url}            
\usepackage{amsfonts}       
\usepackage{nicefrac}       
\usepackage{microtype}      
\usepackage{xcolor}         
\usepackage{adjustbox}
\usepackage{amsthm}
\usepackage{epstopdf}
\usepackage{xcolor}
\usepackage{mathtools}
\usepackage{mathrsfs}
\usepackage{graphicx}
\usepackage{subfigure}
\usepackage{paralist}
\usepackage{bm,bbm,amsmath}
\usepackage{wrapfig}
\usepackage[ruled]{algorithm2e}

\usepackage{forest}
\usepackage{xspace}
\usepackage{multirow}
\usepackage{url}
\usepackage{bm}
\usepackage{diagbox}
\usepackage{float}
\allowdisplaybreaks

\usepackage[accepted]{icml2027}
\usepackage{hyperref}

\usepackage{amsmath}
\usepackage{amssymb}
\usepackage{mathtools}
\usepackage{amsthm}

\usepackage[capitalize,noabbrev]{cleveref}

\usepackage[textsize=tiny]{todonotes}

\usepackage{fontawesome5}
\usepackage{tikz}
\usepackage{tikz-3dplot}

\usetikzlibrary{arrows.meta,positioning,calc,backgrounds,shadows.blur,shapes.geometric}
\usepackage{needspace}
\usepackage[breakable]{tcolorbox}
\newtcolorbox{promptcasebox}{
  breakable,
  sharp corners,
  colback=white,
  colframe=black,
  boxrule=0.6pt,
  left=7pt,
  right=7pt,
  top=4pt,
  bottom=4pt,
  before skip=2pt,
  after skip=8pt,
  fontupper=\small\linespread{0.96}\selectfont\setlength{\parskip}{2.2pt}\sloppy
}
\newcommand{\promptcasecaption}[2]{%
  \begingroup\captionsetup{hypcap=false}\captionof{table}{#1}\label{#2}\endgroup
}
\newcommand{\specjson}[1]{{\raggedright\ttfamily\footnotesize #1\par}}
\definecolor{specdraft}{HTML}{E94F0A}
\definecolor{spectarget}{HTML}{0066E6}

\usepackage{amsmath}
\usepackage{amssymb}
\usepackage{mathtools}
\usepackage{amsthm}
\usepackage{dsfont}
\usepackage{lipsum}
\usepackage{bm,bbm}
\usepackage{bbding}
\usepackage{enumitem}
\usepackage{natbib}%
\usepackage{xspace}
\usepackage[utf8]{inputenc} 
\usepackage[T1]{fontenc}    
\usepackage{hyperref}       
\usepackage{url}            
\usepackage{amsfonts}       
\usepackage{nicefrac}       
\usepackage{microtype} 
\usepackage{multirow}
\usepackage{graphicx}
\usepackage{subfigure}
\usepackage[font=small,labelfont=bf]{caption}
\usepackage{subfloat}
\usepackage{float}
\usepackage{accents}
\usepackage{hhline}
\usepackage{wrapfig}
\usepackage{booktabs}
\usepackage{verbatim}
\usepackage{setspace}
\usepackage{tcolorbox}
\definecolor{mydarkblue}{rgb}{0,0.08,0.45}

\hypersetup{
    colorlinks,
    breaklinks,
    linkcolor = blue,
    citecolor = blue,
    urlcolor  = blue,
}

\def \x {\mathbf{x}}

\def \w {\mathbf{w}}

\def \v {\mathbf{v}}

\makeatletter
\let\save@mathaccent\mathaccent
\newcommand*\if@single[3]{%
  \setbox0\hbox{${\mathaccent"0362{#1}}^H$}%
  \setbox2\hbox{${\mathaccent"0362{\kern0pt#1}}^H$}%
  \ifdim\ht0=\ht2 #3\else #2\fi
  }
\newcommand*\rel@kern[1]{\kern#1\dimexpr\macc@kerna}
\newcommand*\widebar[1]{\@ifnextchar^{{\wide@bar{#1}{0}}}{\wide@bar{#1}{1}}}
\newcommand*\wide@bar[2]{\if@single{#1}{\wide@bar@{#1}{#2}{1}}{\wide@bar@{#1}{#2}{2}}}
\newcommand*\wide@bar@[3]{%
  \begingroup
  \def\mathaccent##1##2{%
    \let\mathaccent\save@mathaccent
    \if#32 \let\macc@nucleus\first@char \fi
    \setbox\z@\hbox{$\macc@style{\macc@nucleus}_{}$}%
    \setbox\tw@\hbox{$\macc@style{\macc@nucleus}{}_{}$}%
    \dimen@\wd\tw@
    \advance\dimen@-\wd\z@
    \divide\dimen@ 3
    \@tempdima\wd\tw@
    \advance\@tempdima-\scriptspace
    \divide\@tempdima 10
    \advance\dimen@-\@tempdima
    \ifdim\dimen@>\z@ \dimen@0pt\fi
    \rel@kern{0.6}\kern-\dimen@
    \if#31
      \overline{\rel@kern{-0.6}\kern\dimen@\macc@nucleus\rel@kern{0.4}\kern\dimen@}%
      \advance\dimen@0.4\dimexpr\macc@kerna
      \let\final@kern#2%
      \ifdim\dimen@<\z@ \let\final@kern1\fi
      \if\final@kern1 \kern-\dimen@\fi
    \else
      \overline{\rel@kern{-0.6}\kern\dimen@#1}%
    \fi
  }%
  \macc@depth\@ne
  \let\math@bgroup\@empty \let\math@egroup\macc@set@skewchar
  \mathsurround\z@ \frozen@everymath{\mathgroup\macc@group\relax}%
  \macc@set@skewchar\relax
  \let\mathaccentV\macc@nested@a
  \if#31
    \macc@nested@a\relax111{#1}%
  \else
    \def\gobble@till@marker##1\endmarker{}%
    \futurelet\first@char\gobble@till@marker#1\endmarker
    \ifcat\noexpand\first@char A\else
      \def\first@char{}%
    \macc@nested@a\relax111{\first@char}%
  \fi
  \endgroup
}
\DeclareRobustCommand\onedot{\futurelet\@let@token\@onedot}
\def\@onedot{\ifx\@let@token.\else.\null\fi\xspace}

\makeatother

\definecolor{DSgray}{cmyk}{0,1,0,0}
\definecolor{DSblue}{cmyk}{1,0,0,0}

\definecolor{myblue}{RGB}{68,114,196}

\theoremstyle{definition}

\usepackage{appendix}

\def \epsilon {\varepsilon}

\usepackage[textsize=tiny]{todonotes}
\usepackage{prettyref}

\newcommand{\savehyperref}[2]{\texorpdfstring{\hyperref[#1]{#2}}{#2}}
\newrefformat{eq}{\savehyperref{#1}{Eq.~(\ref*{#1})}}
\newrefformat{eqn}{\savehyperref{#1}{Equation~\ref*{#1}}}
\newrefformat{lem}{\savehyperref{#1}{Lemma~\ref*{#1}}}
\newrefformat{lemma}{\savehyperref{#1}{Lemma~\ref*{#1}}}
\newrefformat{def}{\savehyperref{#1}{Definition~\ref*{#1}}}
\newrefformat{line}{\savehyperref{#1}{Line~\ref*{#1}}}
\newrefformat{thm}{\savehyperref{#1}{Theorem~\ref*{#1}}}
\newrefformat{corr}{\savehyperref{#1}{Corollary~\ref*{#1}}}
\newrefformat{cor}{\savehyperref{#1}{Corollary~\ref*{#1}}}
\newrefformat{sec}{\savehyperref{#1}{Section~\ref*{#1}}}
\newrefformat{app}{\savehyperref{#1}{Appendix~\ref*{#1}}}
\newrefformat{appendix}{\savehyperref{#1}{Appendix~\ref*{#1}}}
\newrefformat{assum}{\savehyperref{#1}{Assumption~\ref*{#1}}}
\newrefformat{ex}{\savehyperref{#1}{Example~\ref*{#1}}}
\newrefformat{fig}{\savehyperref{#1}{Figure~\ref*{#1}}}
\newrefformat{alg}{\savehyperref{#1}{Algorithm~\ref*{#1}}}
\newrefformat{rem}{\savehyperref{#1}{Remark~\ref*{#1}}}
\newrefformat{conj}{\savehyperref{#1}{Conjecture~\ref*{#1}}}
\newrefformat{prop}{\savehyperref{#1}{Proposition~\ref*{#1}}}
\newrefformat{proto}{\savehyperref{#1}{Protocol~\ref*{#1}}}
\newrefformat{prob}{\savehyperref{#1}{Problem~\ref*{#1}}}
\newrefformat{claim}{\savehyperref{#1}{Claim~\ref*{#1}}}
\newrefformat{que}{\savehyperref{#1}{Question~\ref*{#1}}}
\newrefformat{op}{\savehyperref{#1}{Open Problem~\ref*{#1}}}
\newrefformat{fn}{\savehyperref{#1}{Footnote~\ref*{#1}}}
\allowdisplaybreaks

\icmltitlerunning{SpecRUA: Speculative Robot-Use Agents}

\begin{document}

\twocolumn[
    \icmltitle{SpecRUA: Speculative Robot-Use Agents}

    \icmlsetsymbol{equal}{*}

    \begin{icmlauthorlist}
        \mbox{%
        \icmlauthor{Yu-Yang Qian}{keylab,ai}
        \icmlauthor{Xinghao Xie}{keylab,ai}
        \icmlauthor{Yuanbo Yang}{ucsd}
        \icmlauthor{Lanxiang Hu}{ucsd}
        \icmlauthor{Shaoxiong Duan}{ucsd}
        \icmlauthor{Hao Zhang}{ucsd}
        \icmlauthor{Peng Zhao}{keylab,ai}%
        }
    \end{icmlauthorlist}
    \vskip 0.15in
    \centerline{%
        \href{https://lamda-effml.github.io/blogs/specrua/}{\textcolor{black}{\faGlobe~Blog}}\qquad
        \href{https://github.com/LAMDA-effML/SpecRUA}{\textcolor{black}{\faGithub~GitHub}}%
    }
    \icmlaffiliation{ucsd}{University of California San Diego}
    \icmlaffiliation{ai}{School of Artificial Intelligence, Nanjing University}
    \icmlaffiliation{keylab}{State Key Laboratory for Novel Software Technology, Nanjing University}
    \icmlcorrespondingauthor{Peng Zhao}{zhaop@lamda.nju.edu.cn}

    \icmlkeywords{Embodied AI, Fast Inference, Parallel Decoding, Efficiency}

    \vskip 0.2in
]

\printAffiliationsAndNotice{} 

\begin{abstract}
    Robot-use agents (RUAs) have emerged as a promising paradigm for robotic manipulation, where a large language model (LLM) operates a robot through a multi-turn loop of reasoning, tool calls, and actions. However, a critical issue of RUAs is the high end-to-end latency, since each action requires multiple rounds of reasoning and tool calls. Speculation is a natural way to reduce such latency and improve efficiency, but it is challenging to extend existing speculation from digital agents to the physical world, where actions are irreversible, slow, and state-changing. In this work, we propose SpecRUA (\emph{Speculative Robot-Use Agents}), a parallel speculation framework tailored to physical embodied agents. SpecRUA uses a fast local drafter to overlap speculative work with both LLM reasoning and robot execution. Specifically, we view an RUA episode as a sequence of stages separated by actions, and introduce two components: (i) \emph{read-only speculation}, which, within a stage, predicts the tool calls needed by the LLM and executes them in parallel with its reasoning, thereby reducing the query rounds of the LLM; and (ii) \emph{action speculation}, which, between stages, prepares the follow-up tool calls during robot execution, and completes them on the actual new observation. Experiments on LIBERO-Pro and RoboTwin demonstrate that SpecRUA reduces the end-to-end latency by up to 19.0\% and the output tokens of the LLM by up to 20.3\%, with comparable task success rates. 
\end{abstract}

\section{Introduction}
\label{sec:introduction}

Embodied intelligence has developed rapidly in recent years, aiming to build robots that can perceive, reason, and act in the physical world. Many efforts have been devoted toward this goal, such as \emph{vision-language-action} (VLA) models~\citep{CoRL'23:RT-2,CoRL'24:OpenVLA,arxiv'24:pi0,arxiv'25:pi05,arxiv'25:GR00T-N1}, which map camera images and language instructions to robot actions, and \emph{world action models} (WAMs)~\citep{RSS'25:UWM,RSS'25:UVA,ICLR'26:CosmosPolicy,CVPR'26:Motus,arxiv'26:WAM}, which further predict future videos together with actions. Despite their impressive performance, these methods may face challenges in generalizing beyond their training distribution.

Recently, \emph{robot-use agents} (RUAs)~\citep{misc'26:Isola-RUA,blog'26:ORA,arxiv'26:OpenRUA,arxiv'26:Guava,arxiv'26:AgentAsPolicy,arxiv'26:RoboHarnessK1} have emerged as a promising alternative. Similar to coding agents~\citep{NeurIPS'24:SWE-agent} and computer-use agents~\citep{NeurIPS'25:OpenCUA}, an RUA lets a large language model (LLM) operate a robot through a ReAct-style loop~\citep{ICLR'23:ReAct}: at each round, the LLM reads the current observation (e.g., camera images and robot states), reasons about the task, and calls a tool. The tools include read-only ones for perception and computation, as well as action tools that move the robot through low-level controllers. The result of each call is then returned to the LLM as the input of the next round. In this way, RUAs inherit the strong generalization ability of LLMs and achieve high performance across diverse tasks.
However, a critical issue of RUAs is the high end-to-end latency: each action requires multiple sequential rounds of reasoning and tool calls. Moreover, in a standard ReAct-style loop, LLM reasoning and robot execution alternate, so the robot stays idle while the LLM reasons, and vice versa. As a result, a single episode can take a long time to complete, limiting the practical deployment of RUAs.

A way to reduce such sequential latency is \emph{speculation}. It originates from speculative execution in processors~\citep{EJCC'59:Stretch}, where future instructions are executed in advance based on predictions, and the results are kept only if the predictions turn out to be correct. Since 2023, this idea has been widely adopted to accelerate LLM inference in the form of \emph{speculative decoding}~\citep{ICML'23:Speculative,arxiv'23:speculative-sampling,survey-parallel-decoding}, where a lightweight draft model rapidly generates candidate tokens that are then verified in parallel by a larger target model, followed by a series of improvements~\citep{ICML'24:Medusa,CoLM'24:Hydra,ICML'24:EAGLE,arxiv'25:EAGLE-3,ICML'24:OSD,arxiv'26:OnlineSPEC,arxiv'26:JetSpec}. 
More recently, speculation has been lifted to the level of agent actions~\citep{ICLR'26:SpeculativeActions,arxiv'25:SpecToolCalls,arxiv'26:SPORK,arxiv'26:SpecWhileReason}. 
For instance, Speculative Actions~\citep{ICLR'26:SpeculativeActions} uses a faster model to predict the future actions of an agent.

In this work, we extend speculation from digital agents to physical agents. The key challenge is that \emph{digital environments can be easily rolled back, but the physical world cannot}. Existing speculation for digital agents either executes predicted actions in a sandbox and rolls back mispredictions~\citep{ICLR'26:SpeculativeActions}, or executes only read-only calls and holds each state-changing action until a stronger model verifies it~\citep{arxiv'26:SpecAgent}. Physical actions, however, are \emph{irreversible}, \emph{slow}, and \emph{state-changing}: a mispredicted grasp may knock the object over, an action may take seconds to complete, and the next observation is available only after the action finishes. These properties lead to our critical observation: a physical agent can \emph{neither act before verification, nor observe before execution}. As a result, the agent stays idle for seconds at every action, making it challenging to extend digital speculation to the physical world.

To this end, we propose SpecRUA (\emph{Speculative Robot-Use Agents}), a speculation framework tailored to physical embodied agents. Specifically, since each action changes the state of the physical world, an RUA episode is naturally viewed as a sequence of \emph{stages} separated by actions. Rather than drafting steps for a stronger model to verify, a fast local \emph{drafter} overlaps speculative work with both the reasoning of the cloud LLM (the \emph{target}) and the robot execution, while the target still commits every action. Accordingly, SpecRUA consists of two components: (i) \emph{read-only speculation} within a stage: while the target reasons on the current observation, the drafter predicts and executes the tool calls in advance that the target is likely to need; (ii) \emph{action speculation} between stages: while the robot executes an action, the drafter prepares the follow-up queries and completes them on the actual observation of the next stage; it may also draft the action leading to the next stage, which only the target can commit. 
Experiments on LIBERO-Pro~\citep{arxiv'25:LIBERO-Pro} and RoboTwin~\citep{arxiv'25:RoboTwin2}, with DeepSeek-V4.1-Flash~\citep{misc'26:DeepSeek-V4.1-Flash} as the target and Qwen3.6-35B-A3B~\citep{misc'26:Qwen3.6} as the drafter, demonstrate that SpecRUA reduces the end-to-end latency by up to 19.0\% and the output tokens of the target by up to 20.3\%, with comparable task success rates.

\section{Preliminary}
\label{sec:preliminary}

This section first reviews speculation methods, and then presents the formulation, followed by a discussion on why existing methods are difficult to apply directly to RUAs.

\subsection{Speculation: From Tokens to Actions}
\label{sec:preliminary-speculation}

In this part, we review how speculation accelerates LLMs at different granularities~\citep{survey-parallel-decoding}, i.e., tokens, sequences, and actions.

\noindent\textbf{Token-level Speculation.~~}
Speculation originates from speculative execution in processors~\citep{EJCC'59:Stretch}, where the processor predicts the outcome of a branch and executes the subsequent instructions in advance. Following this idea, speculative decoding~\citep{ICML'23:Speculative,arxiv'23:speculative-sampling} accelerates a large target model $p_{\v}$ with a smaller draft model $q_{\w}$: the draft model rapidly generates $k$ draft tokens, which are then verified by the target model in parallel. Each draft token $x_i$ is accepted with probability $\min\{1, p_{\v}(x_i \mid \x_{<i}) / q_{\w}(x_i \mid \x_{<i})\}$; the tokens before the first rejection are kept, and a corrected token is resampled from the residual distribution, which guarantees that the output distribution is \emph{identical} to that of the target model. Hence, the speedup is governed by the acceptance rate and the drafting cost, and extensive efforts have been made to improve them~\citep{ICML'24:Medusa,CoLM'24:Hydra,ICML'24:EAGLE,arxiv'25:EAGLE-3,ICML'24:OSD,arxiv'26:OnlineSPEC,arxiv'26:JetSpec}.

\vspace{1.5mm}
\noindent\textbf{Sequence-level Speculation.~~}
Beyond individual tokens, recent works extend speculation to longer units, such as reasoning steps. Lookahead Reasoning~\citep{arxiv'25:lookaheadR} lets a draft model propose several future reasoning steps, which are then expanded by the target model in parallel and accepted if they are semantically equivalent to the steps of the target model. SpecReason~\citep{NeurIPS'25:SpecReason} uses a lightweight model to generate intermediate reasoning steps, and lets the base model assess each step and regenerate it only when necessary. Since a whole step can hardly be matched token by token, these methods replace exact distributional verification with semantic verification, trading strict losslessness for longer accepted units and higher speedup. Nevertheless, both token-level and sequence-level speculation only accelerate the generation within a single LLM call, and cannot reduce the number of sequential LLM calls in multi-turn agents.

\vspace{1.5mm}
\noindent\textbf{Task-level Speculation.~~}
For LLM agents that interleave reasoning and acting~\citep{ICLR'23:ReAct}, the end-to-end latency mainly comes from the sequential rounds of LLM calls and tool calls. To reduce this latency, speculation has recently been lifted to the level of agent actions~\citep{ICLR'26:SpeculativeActions,arxiv'25:SpecToolCalls,arxiv'26:SPORK,arxiv'26:SpecWhileReason}. Speculative Actions~\citep{ICLR'26:SpeculativeActions} employs a faster model to predict the future actions of an agent (e.g., API calls) and executes them in parallel, and commits a speculative result only when it matches the action actually chosen by the agent. To keep the acceleration lossless, it restricts speculative side effects to idempotent, reversible, or sandboxed ones, and repairs mispredictions by rollback or compensating actions. Similarly, speculative tool calling~\citep{arxiv'25:SpecToolCalls,arxiv'26:SPORK,arxiv'26:SpecWhileReason} predicts the next tool call of an agent and executes it in parallel with the remaining reasoning, so that the tool latency is hidden whenever the prediction is correct. Moreover, SpecAgent~\citep{arxiv'26:SpecAgent} avoids rollback by letting a weak model draft a segment of the trajectory, in which read-only tool calls are executed directly and the first state-changing action is held until a strong model verifies it.

\subsection{Robot-Use Agents}
\label{sec:preliminary-rua}

In this part, we first formulate RUAs and their end-to-end latency, then review existing methods for accelerating them, and finally discuss why action-level speculation is difficult to apply directly to RUAs.

\begin{figure*}[t]
    \centering
    \includegraphics[width=\textwidth]{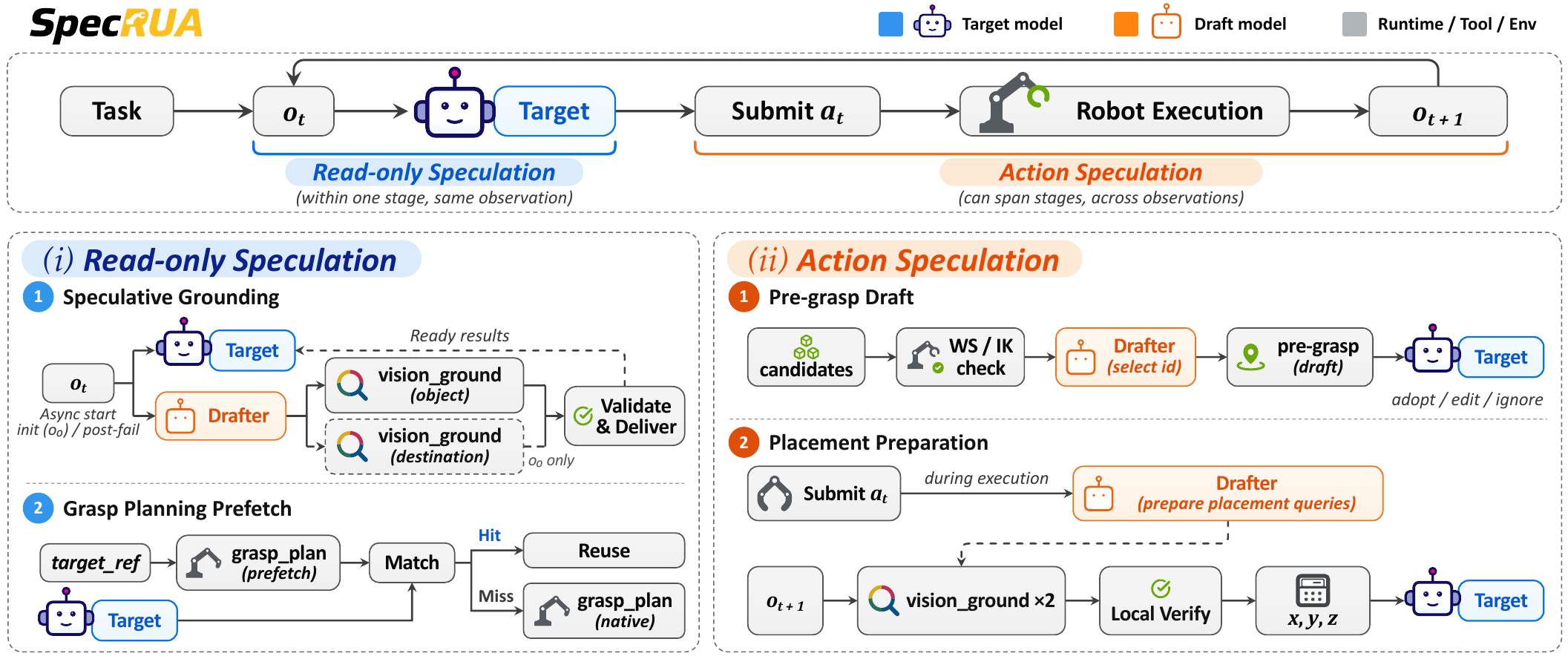}
    \caption{Illustration of our SpecRUA framework. (i)~Within a stage, read-only speculation runs in parallel with the reasoning of the target: at the start of an episode or after a failed action, the drafter predicts and executes grounding calls on the current observation~$o_t$, and the grasp planner is run in advance on a newly localized object.
    (ii)~Between stages, action speculation drafts the pre-grasp motion for the target to adopt, modify, or ignore; during the execution of~$a_t$, it also prepares placement queries, which are completed on the new observation~$o_{t+1}$ with a local check.
    In both components, every action is still committed by the target.}
    \label{fig:specrua-overall-pipeline}
    \vspace{-2mm}
\end{figure*}

\noindent\textbf{Formulation.~~}
Recently, RUAs have emerged as a promising paradigm for robotic manipulation~\citep{blog'26:ORA,arxiv'26:OpenRUA}, where an LLM operates a robot through a multi-turn loop with the physical world. Since actions change the state of the physical world, this loop can be naturally viewed as a sequence of \emph{stages}, each of which ends with one action. Let $o_t$ denote the observation at stage $t$, e.g., camera images and robot states. At stage $t$, the LLM first performs $n_t$ rounds, each consisting of a reasoning step $r_{t,j}$ and a read-only tool call $c_{t,j}$ for perception or computation (e.g., object grounding or geometric calculation), whose result is computed on the current observation and appended to the context. Finally, the LLM issues an action $a_t$ (e.g., moving the end-effector to a target pose), which is executed by a low-level controller and results in a new observation $o_{t+1}$:
\begin{equation*}
    \resizebox{\columnwidth}{!}{$o_t \to \underbrace{r_{t,1} \to c_{t,1} \to \cdots \to r_{t,n_t} \to c_{t,n_t}}_{\text{$n_t$ rounds with read-only tool calls}} \to r_{t,n_t+1} \to a_t \to o_{t+1}.$}
\end{equation*}
In a standard ReAct-style loop~\citep{ICLR'23:ReAct}, as adopted by many existing RUA harnesses~\citep{blog'26:ORA,arxiv'26:OpenRUA}, these steps are performed sequentially: the LLM waits for the result of each tool call, as well as the completion of each action, before it continues reasoning. As a result, the latency of stage $t$ accumulates over $n_t + 1$ LLM calls, $n_t$ tool calls, and one action, whose latencies are denoted by $\Delta^{\mathrm{llm}}_{t,j}$, $\Delta^{\mathrm{tool}}_{t,j}$, and $\Delta^{\mathrm{act}}_{t}$, respectively. Hence, the robot remains idle during the LLM calls, and the LLM remains idle during the action execution. 

\vspace{1.5mm}
\noindent\textbf{Accelerating RUAs.~~}
To accelerate RUAs and, more broadly, LLM-based embodied agents, various attempts have been made. One line of work reduces the number of LLM calls: code-as-policy methods~\citep{ICRA'23:CaP,arxiv'26:CaP-X} let the LLM write a program once and then execute it without further calls, ChunkAct~\citep{arxiv'26:ChunkAct} launches a chunk of chained primitives with a single call, and AgenticCache~\citep{MLSys'26:AgenticCache} reuses cached plans to skip per-step LLM calls. Another line reduces the cost of each call, e.g., by distilling frontier models into a compact agent~\citep{arxiv'26:Guava} or decoding function calls in parallel~\citep{arxiv'26:SimpleTool}. A third line overlaps LLM reasoning with execution, e.g., by executing independent tool calls in parallel~\citep{ICML'24:LLMCompiler}, or by planning the next steps while the robot is still moving~\citep{arxiv'26:PACE,arxiv'26:TypeGo,COLM'26:DecouplePlanControl}. Complementary to these efforts, this work adopts \emph{speculation}, which keeps the target LLM in charge of every decision on actual observations, while using a fast drafter to prepare useful work in advance.

A natural way to speculate in RUAs is action-level speculation, which has achieved promising speedups for digital agents, either by executing predicted actions in advance and rolling back mispredicted ones~\citep{ICLR'26:SpeculativeActions}, or by holding each state-changing action until it is verified~\citep{arxiv'26:SpecAgent}. For RUAs, however, a key difference arises: \emph{digital environments can be easily rolled back, but the physical world cannot}. Physical actions are \emph{irreversible}, e.g., a mispredicted grasp may knock the object over, so executing them in advance may cause errors that are difficult to undo. Moreover, they are \emph{slow} and \emph{state-changing}: holding $a_t$ until it is verified avoids such errors, but the LLM still stays idle during $\Delta^{\mathrm{act}}_t$, since the follow-up tool calls depend on $o_{t+1}$, which is available only after $a_t$ is executed. As a result, extending existing speculation methods to RUAs can be challenging. Notably, processors face a similar problem: they hold speculative results in a reorder buffer~\citep{ISCA'85:ReorderBuffer,TC'90:RUU} until the prediction is confirmed, while continuing to execute subsequent instructions instead of stalling. Following this principle, we introduce SpecRUA in the next section, which speculates on read-only tool calls both within and between stages, while every action is committed only by the target.

\section{Our Approach}
\label{sec:approach}

This section introduces our SpecRUA framework. As shown in Figure~\ref{fig:specrua-overall-pipeline}, our framework consists of two components:
\vspace{-2mm}
\begin{itemize}[itemsep=0pt,leftmargin=1.5em]
    \item \emph{Read-only Speculation} works within a stage: it executes the read-only tool calls that the target is likely to need in parallel with its reasoning.
    \item \emph{Action Speculation} works between stages: while the robot executes an action, it prepares the follow-up queries and completes them on the new observation; it may also draft the next action for the target to confirm.
\end{itemize}
\vspace{-1mm}
In short, unlike digital agents, a physical agent can neither act before verification nor observe before execution. SpecRUA works within both constraints: the drafter speculates on what the target needs to \emph{know}; and it decides \emph{what} to observe in the future, while the robot is still moving.

\subsection{Read-only Speculation}
\label{sec:read-only-speculation}

In this part, we introduce read-only speculation, which predicts the read-only tool calls that the target is likely to need and executes them in advance on the current observation, so that the target can directly use their results, which saves the LLM latency $\Delta^{\mathrm{llm}}_{t,j}$ of issuing each call $c_{t,j}$ and overlaps its execution time $\Delta^{\mathrm{tool}}_{t,j}$ with the reasoning of the target. Since such calls do not change the physical world, their results remain valid for the target. Specifically, read-only speculation consists of two parts: (i) \emph{speculative grounding} at phase boundaries, where the drafter predicts the grounding queries for the task-relevant objects; and (ii) \emph{grasp planning prefetch}, where the grasp planner is run on a newly localized object by simple rules. Different from drafting the trajectory for a stronger model to verify~\citep{arxiv'26:SpecAgent}, the drafter here runs alongside the target only at a few predictable points, and the target keeps its original role.

\noindent\textbf{Speculative Grounding at Phase Boundaries.~~}
Although the tool calls of the target are generally hard to predict, they become highly predictable at phase boundaries, i.e., when a sub-task such as grasping or placing begins or restarts: at the start of an episode, the target first needs to locate the objects named in the task, and after a failed action, it needs to locate the relevant object again. Therefore, at such an observation, SpecRUA launches drafter tasks in parallel with the first request of the target. Each task either issues one grounding call for a task-relevant object or interaction part (e.g., a handle), or abstains. The call is then executed on a frozen snapshot of this observation, so that its result is an actual measurement of the current state.

\noindent\textbf{Grasp Planning Prefetch.~~}
Some tool calls directly follow previous results, such as grasp planning, which takes a localized object as input, so their arguments can be determined without the drafter. Thus, once an object is localized on the current observation, SpecRUA runs the grasp planner on the top-ranked candidate in the background, provided that the remaining arguments are unambiguous. When the target later issues the same call on the same observation, it directly receives the prefetched result, or only waits for its remaining execution; otherwise, the call is executed as usual. In this way, the execution time $\Delta^{\mathrm{tool}}_{t,j}$ of grasp planning overlaps with the reasoning of the target, without any additional drafter call.

\noindent\textbf{Validation and Delivery.~~}
The speculative results are validated and delivered before each request of the target. A result is discarded if its observation is outdated or it duplicates a completed query, and pending tasks are canceled once the target issues an action. The remaining results are compacted into short measurements (e.g., object centers and visible bounding boxes), and appended to the next request with a note that they apply only to the current observation. Moreover, a result that is not ready is simply delivered later or discarded, so the drafter never delays the target.

\subsection{Action Speculation}
\label{sec:action-speculation}

In this part, we introduce action speculation, which makes use of the time between stages. Once the target commits an action $a_t$, the robot takes $\Delta^{\mathrm{act}}_t$, often several seconds, to execute it, during which the target would otherwise stay idle. After the action, the target usually needs to measure the new state before deciding the next action, e.g., locating the held object and the destination after a grasp. These tool calls cannot be executed in advance, since $a_t$ changes the state, and the new observation $o_{t+1}$ exists only after $a_t$ finishes. Hence, simply holding $a_t$ until it is verified~\citep{arxiv'26:SpecAgent} still leaves $\Delta^{\mathrm{act}}_t$ unused. Our key insight is that deciding \emph{what to query} does not require the new observation, as it can be inferred from the committed action and the plan of the target. Therefore, action speculation decouples the \emph{preparation} of the follow-up queries, which overlaps with $\Delta^{\mathrm{act}}_t$, from their \emph{execution} on the actual new observation. Formally, let $m$ denote the number of follow-up queries and $\Delta^{\mathrm{prep}}_t$ the time for the drafter to prepare them. Ideally, when the preparation succeeds, the latency from committing $a_t$ to obtaining their results is reduced from $L^{\mathrm{seq}}_t$ to $L^{\mathrm{spec}}_t$:
\begin{align*}
    L^{\mathrm{seq}}_t &= \Delta^{\mathrm{act}}_t + \textstyle\sum_{j=1}^{m} \big(\Delta^{\mathrm{llm}}_{t+1,j} + \Delta^{\mathrm{tool}}_{t+1,j}\big), \\
    L^{\mathrm{spec}}_t &= \max\big\{\Delta^{\mathrm{act}}_t, \Delta^{\mathrm{prep}}_t\big\} + \textstyle\sum_{j=1}^{m} \Delta^{\mathrm{tool}}_{t+1,j}.
\end{align*}
That is, the $m$ LLM rounds that the target would spend issuing these queries are saved, and the preparation is hidden behind the robot execution as long as $\Delta^{\mathrm{prep}}_t \le \Delta^{\mathrm{act}}_t$.

\vspace{0.5mm}
\noindent\textbf{Query Preparation during Execution.~~}
When the target commits an action $a_t$ that may carry a held object (e.g., a grasp), the drafter decides from $a_t$, the plan of the target, and $o_t$ whether the next phase is to place the held object. If so, it outputs the \emph{roles} of the next phase, e.g., the moving object and the destination; otherwise, it abstains. In addition, the drafter checks on $o_t$ whether both objects are clearly visible and unambiguous, which serves as an early review of the follow-up queries. Note that the drafter only decides what to query, and does not output any coordinates.

\vspace{0.5mm}
\noindent\textbf{Query Completion on the Actual Observation.~~}
Once $a_t$ finishes, the prepared queries are completed on the actual new observation $o_{t+1}$, so that their results remain actual measurements. Specifically, SpecRUA proceeds only if $a_t$ succeeds and the preparation is ready in time, and then executes two grounding calls on $o_{t+1}$ for the moving object and the destination. Instead of making the target wait for another drafter review, SpecRUA reuses the early review on $o_t$, and verifies it locally with two physical invariants observed from a static camera: from $o_t$ to $o_{t+1}$, the destination stays still and the moving object moves rigidly with the gripper. If the early review or this check fails, the drafter reviews the new measurements as a fallback. SpecRUA then computes the aligned and contact positions of the end-effector for placement (Appendix~\ref{sec:appendix-implementation}), and delivers them to the target as conditional candidates. Under the same grasp and orientation, these world-frame targets remain reusable as fixed waypoints, so SpecRUA skips repeated measurements while the local check passes (assuming unchanged orientation).

\needspace{3\baselineskip}
\noindent\textbf{Pre-grasp Draft.~~}
Besides preparing queries, the drafter also drafts the action leading to the next stage, e.g., the motion to the pre-grasp pose. When the target only calls the grasp planner and the gripper is open, the drafter selects one of the feasible grasp candidates returned by the planner, or abstains. SpecRUA then copies the selected candidate into an action call $\hat{a}_t$ (its pre-grasp pose into a motion call on LIBERO-Pro, or its candidate ID into a \texttt{grasp\_execute} call on RoboTwin; Appendix~\ref{sec:appendix-implementation}), and appends it to the next request of the target as an unexecuted draft, which the target can adopt, modify, or ignore.

\subsection{Infrastructure Optimization}
\label{sec:infra-optimization}

We implement SpecRUA on top of the ORA harness~\citep{blog'26:ORA}, keeping its base system prompts, tools, and official evaluation unchanged, with the following two designs.

\noindent\textbf{Non-intrusive Integration with the Target Loop.~~}
To keep the target loop and the role of the target unchanged, SpecRUA attaches the drafter to the agent loop of ORA through a few hooks. When speculation is disabled, no hook is installed, and the loop is identical to that of ORA. Speculative results are appended at the end of the next target request, so that the request prefix and thus the prompt cache of the target are preserved. Similarly, each drafter request is assembled from a copy of the context, and is excluded from the token-usage statistics of the target.

\noindent\textbf{Isolated and Cancelable Drafter Execution.~~}
Each drafter request runs in a background thread with its own connection, and is canceled when it becomes outdated or times out. For read-only speculation, each speculative tool call is executed in an isolated read-only runtime pinned to a snapshot of its source observation, and its outputs are imported into the main loop only after the call completes. Finally, waiting is bounded: read-only speculation never delays the target; action speculation waits at most $2$ seconds after the action would end on a real robot for query preparation, at most $2$ seconds for the pre-grasp draft, and at most the $30$-second request timeout for a fallback placement review (averaging $3.0$ seconds per fallback in practice, see Appendix~\ref{sec:appendix-details}). Whenever a drafter task fails, times out, or becomes outdated, its result is simply discarded.

\begin{table*}[t]
    \centering
    \caption{Comparison of ORA and SpecRUA on LIBERO-Pro and RoboTwin. We report the task success rate (Acc $\uparrow$, \%), the estimated end-to-end latency (Time $\downarrow$, seconds), the number of robot actions (\#Act $\downarrow$), and the output tokens of the target (Out $\downarrow$, thousands) per episode, averaged over the same cases and seeds, as well as paired win/loss counts against ORA (Win/Loss), where a win means finishing faster on the same task and seed. Relative changes with respect to ORA are shown in parentheses.}
    \vspace{-1mm}
    \renewcommand{\arraystretch}{1.0}
    \resizebox{\textwidth}{!}{%
        \begin{tabular}{l lllll lllll}
            \toprule
            \multirow{2}{*}{\textbf{Method}}
            & \multicolumn{5}{c}{\textbf{LIBERO-Pro}}
            & \multicolumn{5}{c}{\textbf{RoboTwin}} \\
            \cmidrule(lr){2-6} \cmidrule(lr){7-11}
                & Acc $\uparrow$ & Time $\downarrow$ & \#Act $\downarrow$ & Out $\downarrow$ & Win/Loss
                & Acc $\uparrow$ & Time $\downarrow$ & \#Act $\downarrow$ & Out $\downarrow$ & Win/Loss \\
            \midrule
            ORA & 82.1 & 795.0 & 23.0 & 79.6 & --- & 73.3 & 1145.7 & 16.0 & 105.3 & --- \\
            \midrule
            +Read-only
            & 87.1 & 735.4 {\scriptsize($-$7.5\%)} & 20.1 {\scriptsize($-$12.6\%)} & 73.6 {\scriptsize($-$7.6\%)} & 135 / 105
            & 78.0 & 1000.0 {\scriptsize($-$12.7\%)} & 12.6 {\scriptsize($-$21.1\%)} & 88.7 {\scriptsize($-$15.8\%)} & 84 / 66 \\
            +Action
            & 85.4 & 726.5 {\scriptsize($-$8.6\%)} & 20.7 {\scriptsize($-$10.1\%)} & 72.8 {\scriptsize($-$8.5\%)} & 129 / 111
            & 78.7 & 1008.6 {\scriptsize($-$12.0\%)} & 13.7 {\scriptsize($-$14.6\%)} & 88.8 {\scriptsize($-$15.6\%)} & 91 / 59 \\
            \textbf{SpecRUA}
            & \textbf{87.9} & \textbf{644.2} {\scriptsize($-$19.0\%)} & \textbf{19.1} {\scriptsize($-$16.9\%)} & \textbf{63.4} {\scriptsize($-$20.3\%)} & \textbf{151 / 89}
            & \textbf{80.7} & \textbf{941.6} {\scriptsize($-$17.8\%)} & \textbf{11.6} {\scriptsize($-$27.2\%)} & \textbf{84.9} {\scriptsize($-$19.4\%)} & \textbf{92 / 58} \\
            \bottomrule
        \end{tabular}
    }
    \label{tab:main}
\end{table*}

\section{Experiments}
\label{sec:experiment}

In this section, we present the empirical evaluations.
We aim to answer the following research questions:

\vspace{-3mm}
\begin{itemize}[itemsep=0pt,leftmargin=2.2em,labelwidth=*,align=left]
    \item[\textbf{Q1.}] Can SpecRUA reduce the latency and target token usage of RUAs while maintaining task success rates?
    \item[\textbf{Q2.}] How do read-only and action speculation reduce latency, and what overhead does the drafter introduce?
    \item[\textbf{Q3.}] How much does each mechanism contribute to the overall effectiveness of SpecRUA?
\end{itemize}
\vspace{-2mm}

\subsection{Experimental Setup}
\label{sec:exp-setup}

In this part, we introduce the experimental setup, including the benchmarks, models, contenders, and metrics.

\vspace{1.5mm}
\noindent\textbf{Benchmarks.~~}
We conduct experiments on two simulated manipulation benchmarks with different embodiments: (i) \emph{LIBERO-Pro}~\citep{arxiv'25:LIBERO-Pro}, which perturbs the object positions (Swap suites) or the task instructions (Task suites) of LIBERO~\citep{NeurIPS'23:LIBERO}, and runs a single-arm Franka Panda in MuJoCo; and (ii) \emph{RoboTwin 2.0}~\citep{arxiv'25:RoboTwin2}, which runs a dual-arm ALOHA robot in randomized tabletop scenes. For the main evaluation, we use $240$ cases ($80$ tasks $\times$ $3$ seeds) from LIBERO-Pro and $150$ cases ($50$ tasks $\times$ $3$ seeds) from RoboTwin. All methods are evaluated on the same cases and seeds, and success is judged only by the official check of each benchmark.

\vspace{1.5mm}
\noindent\textbf{Harness and Models.~~}
All methods are built on the preview version of the ORA harness~\citep{blog'26:ORA}, with identical base system prompts, tools, context management, and budgets (at most $80$ robot decisions, $400$ model calls, and $3{,}600$ seconds per episode). The target is DeepSeek-V4.1-Flash~\citep{misc'26:DeepSeek-V4.1-Flash}, accessed through a remote OpenAI-compatible API, with low reasoning effort on LIBERO-Pro and high reasoning effort on RoboTwin, following the default ORA setting. The drafter is Qwen3.6-35B-A3B in FP8~\citep{misc'26:Qwen3.6}, served locally by vLLM~\citep{SOSP'23:vLLM} on a single NVIDIA A800 GPU with thinking disabled. We defer more experimental details to Appendix~\ref{sec:appendix_experiment}.

\vspace{1.5mm}
\noindent\textbf{Contenders.~~}
We compare the following methods: (i) \emph{ORA}, the original harness without speculation; (ii) \emph{+Read-only}, which adds read-only speculation (Section~\ref{sec:read-only-speculation}); (iii) \emph{+Action}, which adds action speculation (Section~\ref{sec:action-speculation}); and (iv) \emph{SpecRUA}, which enables both components. Since SpecRUA leaves the target model, base system prompts, and tools unchanged, these comparisons isolate the effect of the speculation layer.

\vspace{1.5mm}
\noindent\textbf{Metrics.~~}
We evaluate all methods on four main metrics: (i) \emph{success rate} (Acc), given by the official check; (ii) \emph{estimated end-to-end latency} (Time) from reset to termination; (iii) paired \emph{win/loss counts} (Win/Loss) against the reference, where a win means finishing faster on the same task and seed; and (iv) the numbers of \emph{robot actions} (\#Act) and \emph{output tokens} of the target (Out). Raw wall-clock time fluctuates with remote API latency and simulator speed. We therefore estimate end-to-end latency by converting remote API calls to token-based durations and aligning simulated motions with physical time, while keeping all other measured timings and overlaps unchanged (see Appendix~\ref{sec:appendix-latency} for details and raw wall-clock results). In the breakdown analysis, we further report per-episode target LLM calls, inference time, and input tokens, along with fine-grained call, time, and output-token statistics for the targeted parts (Table~\ref{tab:breakdown}). We average over cases and report changes relative to ORA on the same cases.

\begin{table*}[t]
    \centering
    \caption{Per-episode breakdown for the runs in Table~\ref{tab:main}. For the target LLM over the entire episode, we report the number of sequential target calls (\#Calls), estimated target inference time (Inf.\,Time, in seconds), and total target input tokens (In, in millions). We further report target calls (\#Calls), estimated duration (Time, in seconds), and target output tokens (Out, in thousands) in read-only rounds (i) and from each new observation after an action to the next action proposal (ii); intervals in (ii) may include rounds in (i).}
    \vspace{-1mm}
    \renewcommand{\arraystretch}{0.9}
    \setlength{\tabcolsep}{11pt}
    \resizebox{\textwidth}{!}{%
        \begin{tabular}{l ccc ccc ccc}
            \toprule
            \multirow{2}{*}{\textbf{Method}}
                & \multicolumn{3}{c}{\textbf{Target LLM}}
                & \multicolumn{3}{c}{\textbf{(i) Read-only queries}}
                & \multicolumn{3}{c}{\textbf{(ii) Decision after action}} \\
            \cmidrule(lr){2-4} \cmidrule(lr){5-7} \cmidrule(lr){8-10}
                & \#Calls $\downarrow$ & Inf.\,Time $\downarrow$ & In $\downarrow$
                & \#Calls $\downarrow$ & Time $\downarrow$ & Out $\downarrow$
                & \#Calls $\downarrow$ & Time $\downarrow$ & Out $\downarrow$ \\
            \midrule
            \multicolumn{10}{c}{\textbf{LIBERO-Pro}} \\
            \midrule
            ORA        & 38.0 & 503.9 & 5.92 & 13.1 & 243.6 & 32.1 & 32.2 & 493.2 & 67.5 \\
            +Read-only & 33.9 & 466.7 & 5.01 & 12.1 & 222.0 & 30.5 & 28.1 & 452.1 & 61.4 \\
            +Action    & 33.9 & 461.1 & 5.26 & 11.4 & 208.6 & 27.9 & 28.3 & 452.5 & 60.9 \\
            \textbf{SpecRUA}
                & \textbf{31.7} & \textbf{403.0} & \textbf{4.46}
                & \textbf{11.0} & \textbf{189.5} & \textbf{26.2}
                & \textbf{26.0} & \textbf{397.7} & \textbf{52.2} \\
            \midrule
            \multicolumn{10}{c}{\textbf{RoboTwin}} \\
            \midrule
            ORA        & 35.2 & 653.1 & 6.24 & 15.5 & 330.5 & 50.6 & 27.2 & 593.6 & 77.5 \\
            +Read-only & 29.4 & 546.4 & 4.58 & 13.7 & 297.6 & 46.4 & 21.7 & 467.1 & 61.6 \\
            +Action    & 30.7 & 549.0 & 5.00 & 14.0 & 296.2 & 45.8 & 22.9 & 473.2 & 62.2 \\
            \textbf{SpecRUA}
                & \textbf{27.4} & \textbf{522.1} & \textbf{4.08}
                & \textbf{12.7} & \textbf{277.3} & \textbf{43.4}
                & \textbf{19.5} & \textbf{420.6} & \textbf{55.8} \\
            \bottomrule
        \end{tabular}
    }
    \label{tab:breakdown}
    \vspace{-1mm}
\end{table*}

\begin{figure*}[t]
    \vspace{-1mm}
    \centering
    \subfigure[Success vs.\ Latency]{\includegraphics[width=0.24\textwidth]{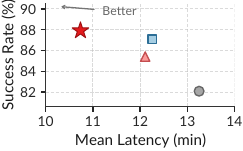}}\hfill
    \subfigure[Latency Quantiles]{\includegraphics[width=0.24\textwidth]{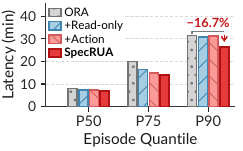}}\hfill
    \subfigure[Success vs.\ Latency]{\includegraphics[width=0.24\textwidth]{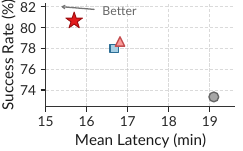}}\hfill
    \subfigure[Latency Quantiles]{\includegraphics[width=0.24\textwidth]{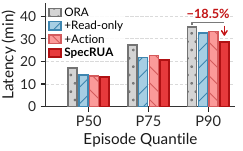}}
    \vspace{-2.0mm}
    \caption{Main evaluation results on LIBERO-Pro (\textbf{a, b}; $240$ cases) and RoboTwin (\textbf{c, d}; $150$ cases). \textbf{(a, c)}~Task success rate versus mean estimated end-to-end latency (upper-left is better). \textbf{(b, d)}~Episode latency quantiles (P50, P75, and P90): while individual components lower the median and upper quartile, combining them in SpecRUA achieves the lowest latency across all quantiles and reduces P90 tail latency by 16.7\% on LIBERO-Pro and 18.5\% on RoboTwin.}
    \label{fig:main-results}
    \vspace{-1mm}
\end{figure*}

\subsection{Main Results}
\label{sec:exp-main}

To answer \textbf{Q1}, we compare SpecRUA and its single-component variants against ORA on LIBERO-Pro and RoboTwin (Table~\ref{tab:main} and Figure~\ref{fig:main-results}).

\vspace{1.5mm}
\noindent\textbf{Overall Performance.~~}
SpecRUA consistently lowers estimated end-to-end latency and target output tokens across both embodiments and reasoning settings while improving task success rates, occupying the upper-left corner on both benchmarks (Figure~\ref{fig:main-results}(a, c)).
Specifically, SpecRUA reduces estimated latency by 19.0\% on LIBERO-Pro and 17.8\% on RoboTwin, cuts target output tokens by 20.3\% and 19.4\%, and raises task success rates by $5.8$ and $7.3$ percentage points, respectively.
It also requires fewer physical robot actions (16.9\% fewer on LIBERO-Pro and 27.2\% fewer on RoboTwin) and finishes faster than ORA on a clear majority of paired episodes (151/89 on LIBERO-Pro and 92/58 on RoboTwin).

\vspace{1.5mm}
\noindent\textbf{Consistency Across Tasks and Outcomes.~~}
Since failed episodes often involve prolonged recovery attempts, a higher success rate alone could lower mean latency.
We therefore evaluate paired cases solved by both ORA and SpecRUA ($188$ on LIBERO-Pro and $105$ on RoboTwin): SpecRUA still reduces mean latency by 17.1\% and 15.2\% (and target output tokens by 18.9\% and 18.0\%), confirming that the speedup holds when both methods complete the task.
The gains are likewise broad rather than concentrated in a few tasks: SpecRUA lowers mean latency while matching or exceeding the success rate of ORA on $58$ of $80$ LIBERO-Pro tasks and $37$ of $50$ RoboTwin tasks.
Moreover, SpecRUA shifts the entire episode latency distribution downward (Figure~\ref{fig:main-results}(b, d)): on LIBERO-Pro, P50, P75, and P90 latency drop by 12.5\%, 29.3\%, and 16.7\% (from $8.0$, $20.0$, and $31.4$ minutes to $7.0$, $14.1$, and $26.2$ minutes), while on RoboTwin they fall by 23.3\%, 24.2\%, and 18.5\% (from $17.0$, $27.3$, and $35.3$ minutes to $13.1$, $20.7$, and $28.8$ minutes; see Appendix~\ref{sec:appendix-details} for full quantile and solved-case statistics).

\vspace{1.5mm}
\noindent\textbf{Effectiveness of Individual Components.~~}
Read-only speculation and action speculation are each effective on their own, moving upward and leftward from ORA in Figure~\ref{fig:main-results}(a, c) by improving task success while lowering mean latency by 7.5\% and 8.6\% on LIBERO-Pro and by 12.7\% and 12.0\% on RoboTwin.
Combining both components yields substantial further gains: compared with the faster single-component variant on each benchmark (+Action on LIBERO-Pro and +Read-only on RoboTwin), full SpecRUA reduces latency by an additional 11.3\% and 5.8\%, respectively, and achieves the best result on every metric in Table~\ref{tab:main}.
This synergy is especially clear in the latency tail (Figure~\ref{fig:main-results}(b, d)): although individual components already compress P50 and P75 latency (by 7.9\%--25.3\% across both benchmarks), they only slightly lower P90 latency (by 0.6\%--2.3\% on LIBERO-Pro and 6.1\%--7.9\% on RoboTwin), whereas combining them cuts P90 by 16.7\% and 18.5\%.
The combined design also broadens task-level consistency, increasing the number of tasks that finish faster without losing accuracy from $48$--$50$ to $58$ of $80$ on LIBERO-Pro and from $30$--$31$ to $37$ of $50$ on RoboTwin.
We next examine how the two components reduce latency within and between stages and quantify the overhead of the drafter.

\subsection{Where Does the Speedup Come From?}
\label{sec:exp-breakdown}

To answer \textbf{Q2}, we analyze the execution traces underlying Table~\ref{tab:main} and report per-episode statistics in Table~\ref{tab:breakdown}.

\vspace{2mm}
\noindent\textbf{Fewer Target LLM Calls.~~}
In ORA, the robot remains idle during each target LLM call (Section~\ref{sec:preliminary-rua}), and target inference accounts for 63.4\% and 57.0\% of mean estimated latency on LIBERO-Pro and RoboTwin (Tables~\ref{tab:main} and~\ref{tab:breakdown}).
By supplying measurements and action drafts in advance, SpecRUA reduces sequential target calls per episode by 16.7\% on LIBERO-Pro and 22.1\% on RoboTwin (Table~\ref{tab:breakdown}, Target LLM), driving most of the target output token reduction in Table~\ref{tab:main}.
Because multi-turn RUA requests resend an expanding interaction history, fewer sequential rounds also cut the total volume of target input tokens processed per episode by 24.6\% on LIBERO-Pro and 34.5\% on RoboTwin.
Overall, reduced target inference time accounts for roughly two thirds of the latency savings on both benchmarks.

\vspace{1.5mm}
\noindent\textbf{Read-only Speculation.~~}
In ORA, stages beginning at phase boundaries---such as episode start, a failed action, or a grasp---account for over half of all read-only tool calls per episode on both benchmarks.
SpecRUA exploits this predictability by speculatively grounding task-relevant objects in the background at episode start and after failed actions (Section~\ref{sec:read-only-speculation}).
For example, after a failed action, the drafter can locate the object again while the target decides how to retry, eliminating a sequential query round that counts in both (i) and (ii) of Table~\ref{tab:breakdown}.
Delivering these measurements in advance lets +Read-only remove about one read-only round per episode on LIBERO-Pro and $1.8$ on RoboTwin, lowering both read-only query time and post-action decision time per episode (Table~\ref{tab:breakdown}).
Within the same stage, grasp-planning prefetch hides tool execution behind target reasoning, serving 49.3\% of target grasp-planning calls in SpecRUA on LIBERO-Pro and 37.0\% on RoboTwin.
Although prefetch hits less frequently on RoboTwin, it hides a much larger fraction of the planning time on hits (99.3\% vs.\ 60.7\% on LIBERO-Pro).
Because grasp planning runs faster on RoboTwin while the target spends more time reasoning per call, most prefetched plans finish before they are requested.

\begin{table}[t]
    \centering
    \caption{Ablation study of the mechanisms in SpecRUA on separate ablation splits ($160$ cases on LIBERO-Pro and $100$ cases on RoboTwin, both disjoint from Table~\ref{tab:main}), where each row disables one mechanism of full SpecRUA. For each benchmark, we report the task success rate (Acc $\uparrow$, \%), the estimated end-to-end latency (Time $\downarrow$, seconds) per episode, and paired win/loss counts against SpecRUA (full) (Win/Loss), where a win means finishing faster on the same task and seed.}
    \vspace{-1mm}
    \renewcommand{\arraystretch}{1.0}
    \setlength{\tabcolsep}{4pt}
    \resizebox{\columnwidth}{!}{%
        \begin{tabular}{l ccc ccc}
            \toprule
            \multirow{2}{*}{\textbf{Variant}} & \multicolumn{3}{c}{\textbf{LIBERO-Pro}} & \multicolumn{3}{c}{\textbf{RoboTwin}} \\
            \cmidrule(lr){2-4} \cmidrule(lr){5-7}
                                              & Acc $\uparrow$ & Time $\downarrow$ & Win/Loss & Acc $\uparrow$ & Time $\downarrow$ & Win/Loss \\
            \midrule
            \textbf{SpecRUA (full)}           & \textbf{87.5}  & \textbf{655.9}    & \textbf{---} & \textbf{84.0} & \textbf{955.6} & \textbf{---} \\
            \midrule
            \multicolumn{7}{c}{\emph{(i) Read-only Speculation}} \\
            \cmidrule{1-7}
            w/o speculative grounding         & 85.0           & 728.3             & 75 / 85      & 80.0          & 1001.0         & 43 / 57 \\
            w/o grasp planning prefetch       & 86.9           & 704.8             & 63 / 97      & 82.0          & 994.8          & 45 / 55 \\
            \midrule
            \multicolumn{7}{c}{\emph{(ii) Action Speculation}} \\
            \cmidrule{1-7}
            w/o pre-grasp draft               & 84.4           & 712.5             & 67 / 93      & 84.0          & 992.1          & 45 / 55 \\
            w/o placement preparation         & 86.9           & 714.3             & 72 / 88      & 82.0          & 995.3          & 45 / 55 \\
            \bottomrule
        \end{tabular}
    }
    \label{tab:ablation}
    \vspace{-2.5mm}
\end{table}

\begin{figure*}[t]
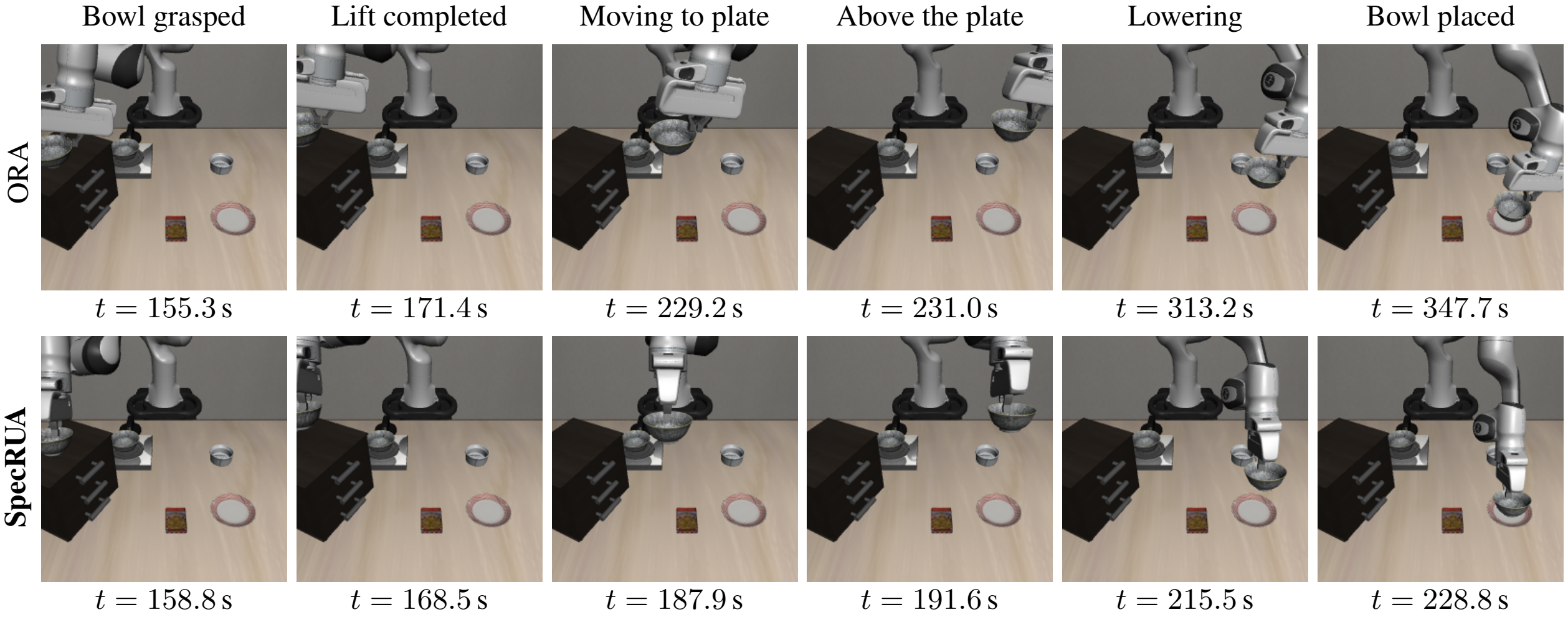

    \centering
    \setlength{\tabcolsep}{1.5pt}
    \renewcommand{\arraystretch}{0.8}
    \newcommand{\caseframe}[1]{\adjustimage{width=0.152\textwidth,valign=m}{figs/4.5-frames/#1.png}}
    \begin{tabular}{@{}c cccccc@{}}
        & {\small Bowl grasped} & {\small Lift completed} & {\small Moving to plate} & {\small Above the plate} & {\small Lowering} & {\small Bowl placed} \\[1mm]
        \rotatebox[origin=c]{90}{\small ORA}
        & \caseframe{case-ora-1} & \caseframe{case-ora-2} & \caseframe{case-ora-3} & \caseframe{case-ora-4} & \caseframe{case-ora-5} & \caseframe{case-ora-6} \\ \noalign{\vskip 0.5mm}
        & {\footnotesize $t = 155.3$\,s} & {\footnotesize $t = 171.4$\,s} & {\footnotesize $t = 229.2$\,s} & {\footnotesize $t = 231.0$\,s} & {\footnotesize $t = 313.2$\,s} & {\footnotesize $t = 347.7$\,s} \\[1mm]
        \rotatebox[origin=c]{90}{\small \textbf{SpecRUA}}
        & \caseframe{case-spec-1} & \caseframe{case-spec-2} & \caseframe{case-spec-3} & \caseframe{case-spec-4} & \caseframe{case-spec-5} & \caseframe{case-spec-6} \\ \noalign{\vskip 0.5mm}
        & {\footnotesize $t = 158.8$\,s} & {\footnotesize $t = 168.5$\,s} & {\footnotesize $t = 187.9$\,s} & {\footnotesize $t = 191.6$\,s} & {\footnotesize $t = 215.5$\,s} & {\footnotesize $t = 228.8$\,s}
    \end{tabular}
    \caption{Case study on the LIBERO-Pro task ``pick the akita black bowl on the top of the cabinet and place it on the plate''. The top and bottom rows show the agent-view frames of ORA and SpecRUA at the same key moments, where $t$ denotes the measured wall-clock time since the start of each episode. Both episodes start from the same scene and pass the official success check. After the lift, ORA issues the next motion $52.0$ seconds later with three target LLM calls, whereas SpecRUA issues it $13.4$ seconds later with one call.}
    \label{fig:case-study}
\end{figure*}

\vspace{1mm}
\noindent\textbf{Action Speculation.~~}
Action speculation targets stage transitions, where the target normally waits for a new observation before issuing follow-up queries or proposing the next grasp motion (Section~\ref{sec:action-speculation}).
Across both benchmarks, +Action lowers cumulative post-action decision time per episode---by 8.3\% on LIBERO-Pro and 20.3\% on RoboTwin---while also reducing read-only query time (Table~\ref{tab:breakdown}).
On LIBERO-Pro, where the drafter prepares placement queries during robot motion, 90.4\% of valid query plans finish within the physical action duration ($\Delta^{\mathrm{prep}}_t \le \Delta^{\mathrm{act}}_t$), allowing follow-up measurements to be completed on the new observation without an extra reasoning round.
On both benchmarks, approximately 70\% of the delivered grasp drafts match the next action committed by the target, shortening grasp-stage decisions.
Combining both yields the fewest target calls and lowest query and post-action times (Table~\ref{tab:breakdown}), with only $4.2$\,s and $<0.1$\,s of critical-path drafter wait (Appendix~\ref{sec:appendix-details}).

\vspace{2mm}
\noindent\textbf{Case Study.~~}
To illustrate how action speculation shortens the decision time between stages, Figure~\ref{fig:case-study} shows a LIBERO-Pro episode, where the robot grasps a black bowl on the top of a cabinet, lifts it, moves it above the plate, and lowers it onto the plate.
In ORA, after the lift, the target spends $52.0$ seconds and three LLM calls to locate the bowl again, compute its offset from the plate, and issue the next motion, while the robot remains idle.
In SpecRUA, once the target commits the lift, the drafter infers that the next phase is placement and prepares the queries for the bowl and the plate during the lift.
After the lift, SpecRUA completes these queries on the new observation and delivers the resulting positions to the target, which uses them in its first call and issues the next motion only $13.4$ seconds after the lift.
All three end-effector coordinates in this command exactly match those computed by SpecRUA for alignment.
Hence, SpecRUA saves the two LLM rounds that the target would otherwise spend issuing the follow-up queries (Section~\ref{sec:action-speculation}).
Overall, grasp-to-placement time drops from $192.4$ seconds in ORA to $70.0$ seconds in SpecRUA.


\subsection{Ablation Study}
\label{sec:exp-ablation}

To answer \textbf{Q3}, we disable one mechanism at a time and compare each variant against full SpecRUA on ablation splits disjoint from Table~\ref{tab:main} ($160$ cases on LIBERO-Pro and $100$ cases on RoboTwin; Table~\ref{tab:ablation}).
Removing any single mechanism degrades full SpecRUA across both benchmarks: mean estimated latency increases by 7.5\%--11.0\% on LIBERO-Pro and 3.8\%--4.8\% on RoboTwin, and every ablated variant finishes slower than full SpecRUA on a majority of paired cases.
Every ablation also increases total target tokens and physical robot actions, while lowering task success in seven of the eight benchmark--variant pairs (with the remaining pair tied).
Notably, removing any mechanism disproportionately re-expands the latency tail---raising P90 latency by 13.7\%--21.0\% on LIBERO-Pro and 4.9\%--14.9\% on RoboTwin, and increasing $>30$-minute episodes from $11$ to $15$--$18$ and from $8$ to $10$--$12$, respectively---mirroring the tail-latency synergy observed in Section~\ref{sec:exp-main}.
On LIBERO-Pro, full SpecRUA also achieves the lowest mean latency across the $118$ cases solved by all five configurations, confirming that every mechanism helps even when task outcomes match.

\vspace{0.5mm}
\noindent\textbf{Read-only Speculation.~~}
Speculative grounding is the single largest contributor across both benchmarks: disabling background localization at episode start and during failure recovery (Section~\ref{sec:read-only-speculation}) forces extra sequential perception rounds, yielding the largest latency increase on both LIBERO-Pro (11.0\%, from $655.9$ to $728.3$ seconds) and RoboTwin (4.8\%, from $955.6$ to $1001.0$ seconds), as well as the largest increases in target tokens and physical robot actions on both benchmarks.
On RoboTwin, it also causes the steepest drop in task success ($4.0$ percentage points, from 84.0\% to 80.0\%) and the most paired losses (43/57), underscoring the importance of prompt object localization in multi-stage recovery.
Grasp-planning prefetch acts through a distinct efficiency channel, overlapping grasp computation with target reasoning rather than removing reasoning rounds.
On LIBERO-Pro, disabling prefetch incurs the most paired losses (63/97), with 90\% of its latency penalty arising on same-outcome pairs; prefetching nearly halves total target waiting across grasp-planning calls (from $34.5$ to $17.9$ seconds per episode) with minimal change in target output tokens, while disabling it on RoboTwin increases latency by 4.1\% and lowers success by $2.0$ percentage points.

\vspace{0.5mm}
\noindent\textbf{Action Speculation.~~}
Disabling either pre-grasp drafting or placement preparation incurs comparable full-split latency penalties on both benchmarks (Table~\ref{tab:ablation}), yet the two mechanisms act through complementary channels across stage transitions (Section~\ref{sec:action-speculation}).
On LIBERO-Pro, removing pre-grasp drafting causes the largest drop in task success ($3.1$ percentage points), whereas on the $118$ commonly solved cases removing placement preparation causes a substantially larger pure latency penalty (12.2\% vs.\ 4.3\%), showing that placement preparation drives larger direct latency savings while pre-grasp drafting also protects grasp reliability.
On RoboTwin, removing pre-grasp drafting leaves task success unchanged at 84.0\% while increasing latency by 3.8\% (with 83\% of the slowdown occurring on same-outcome pairs), highlighting its direct efficiency gain.
By contrast, disabling placement preparation on RoboTwin degrades both latency (by 4.2\%) and task success (by $2.0$ percentage points), and across both benchmarks it produces the steepest P90 tail-latency blowup (21.0\% on LIBERO-Pro and 14.9\% on RoboTwin), confirming that both action-speculation mechanisms remain essential across embodiments.

\section{Conclusion}
\label{sec:conclusion}

In this paper, we propose SpecRUA, a speculation framework that reduces the end-to-end latency of robot-use agents by overlapping speculative work with both LLM reasoning and robot execution. Since physical actions cannot be rolled back, SpecRUA speculates on what the target needs to know, but only proposes what it may do next. Specifically, within a stage, read-only speculation executes the tool calls that the target is likely to need in parallel with its reasoning; between stages, action speculation prepares the follow-up queries during robot execution and completes them on the actual new observation. As a result, all speculative results are actual measurements or unexecuted drafts, and every action is still committed by the target. Experiments on LIBERO-Pro and RoboTwin show that SpecRUA reduces the end-to-end latency by up to 19.0\% and the output tokens of the target by up to 20.3\%, with comparable task success rates.

\bibliography{refer}
\bibliographystyle{icml2027}

\newpage
\appendix
\onecolumn

\section{Related Work}
\label{sec:related-work}

\noindent\textbf{Robot-Use Agents.~~}
Early work on language-guided manipulation uses LLMs to select robot skills, as in SayCan~\citep{CoRL'22:SayCan}, or to compose executable programs, as in Code as Policies~\citep{ICRA'23:CaP}. In robot-use agents (RUAs)~\citep{misc'26:Isola-RUA,blog'26:ORA,arxiv'26:OpenRUA}, the LLM interacts with the robot through a ReAct-style loop~\citep{ICLR'23:ReAct}, revising its decisions based on physical feedback.

Existing RUAs differ in how they expose the capabilities of the robot to the LLM. OpenRUA~\citep{arxiv'26:OpenRUA} gives a coding agent direct access to the native ROS~2 interface, while ORA~\citep{blog'26:ORA} provides a structured harness with perception and motion tools. With the open-weight DeepSeek-V4.1-Flash model, ORA achieves zero-shot success rates of $69.2\%$ on RoboTwin~\citep{arxiv'25:RoboTwin2} and $81.4\%$ on LIBERO-Pro~\citep{arxiv'25:LIBERO-Pro}. Robo-Harness K1~\citep{arxiv'26:RoboHarnessK1} supports spatial reasoning with geometric measurements and visual anchors. Q0-Preview~\citep{misc'26:Q0Preview} computes contact positions and gripper orientations from spatial points, achieving an average success rate of $67.34\%$ on the RoboDojo simulation agent track~\citep{arxiv'26:RoboDojo,misc'26:RoboDojoLeaderboard}. Guava~\citep{arxiv'26:Guava} further studies harness design and distills manipulation capabilities into a compact agent.

\noindent\textbf{Accelerating Robotic Manipulation.~~}
The choice of interface also affects where time is spent during manipulation. Vision-language-action (VLA) models~\citep{CoRL'23:RT-2,CoRL'24:OpenVLA} map observations and instructions directly to actions, making policy inference a natural target for acceleration. Spec-VLA~\citep{EMNLP'25:Spec-VLA} adapts speculative decoding to action tokens by relaxing the acceptance criterion based on action distance. HeiSD~\citep{arxiv'26:HeiSD} combines retrieval- and model-based drafting using kinematic information, and VSpark~\citep{arxiv'26:VSpark} aligns features and reuses continuations for lossless decoding. SpecPrune-VLA~\citep{ICML'26:SpecPrune-VLA} reduces the cost of visual processing through action-aware token pruning. At the trajectory level, SV-VLA~\citep{arxiv'26:SV-VLA} uses a lightweight verifier to decide when to replan during open-loop execution, while SAVE-WAM~\citep{arxiv'26:SAVE-WAM} verifies asynchronously generated actions against updated observations.

In RUAs, even a single grasp can require several rounds of reasoning and tool calls to locate the object and plan the grasp. ChunkAct~\citep{arxiv'26:ChunkAct} reduces the number of LLM calls by grouping manipulation primitives into action chunks, while AgenticCache~\citep{MLSys'26:AgenticCache} reuses cached plans. An alternative is to overlap planning with ongoing execution, as in TypeGo~\citep{arxiv'26:TypeGo}. The challenge is that the outcome of the current motion may invalidate the plan. FastRUA~\citep{blog'26:FastRUA} pipelines reasoning with motion and checks action preconditions at execution time, while RA-RT~\citep{arxiv'26:RA-RT} learns when to schedule the next skill and when to wait for fresh observations. Rather than accelerating visuomotor policies, chunking primitives, or pipelining actions, SpecRUA keeps stepwise target control and reduces perception and reasoning overhead.

\noindent\textbf{Speculation for Tool-Using Agents.~~}
Tool execution can also overlap with the reasoning of the LLM. When the required tool calls are known, LLMCompiler~\citep{ICML'24:LLMCompiler} schedules independent calls in parallel. When the agent is still deciding which tool to use, speculative tool calling~\citep{arxiv'25:SpecToolCalls} hides tool latency by predicting and executing the next call in advance. PASTE~\citep{arxiv'26:PASTE} predicts upcoming calls from recurring patterns, while SPORK~\citep{arxiv'26:SPORK} and Speculate While You Reason~\citep{arxiv'26:SpecWhileReason} use the agent itself to predict its next call.

When the predicted call changes the environment, the agent must account for the effects of a misprediction. Speculative Actions~\citep{ICLR'26:SpeculativeActions} restricts speculative execution to operations that can be safely repeated, isolated, or undone. AOSpec~\citep{arxiv'26:AOSpec} verifies both the predicted action and its starting state, while TomasuLLM~\citep{arxiv'26:TomasuLLM} executes calls out of order in isolated sandboxes and commits their results in order.

Even when the tool result is ready, confirming the prediction can still cost the target a full round of reasoning. Recent work also seeks to eliminate such rounds. SPAgent~\citep{arxiv'25:SPAgent} skips verification for predictable information-gathering steps. Speculative Macro Commit~\citep{arxiv'26:SMC} commits a sequence of calls matching a learned macro once the first action is verified. SpecAgent~\citep{arxiv'26:SpecAgent} lets a weaker model execute read-only calls while drafting a trajectory and holds the first state-changing action until a stronger model verifies the draft.

For RUAs, holding a physical action until verification avoids the need for rollback, but leaves open how to use the time the robot spends executing it. For example, while the robot grasps a cup to place it on a saucer, the drafter can already identify the two objects to locate, even though their positions after the grasp can only be measured once the motion ends. SpecRUA exploits this distinction between deciding what to query and obtaining the measurements. Within a stage, the drafter runs read-only calls while the target reasons. Between stages, it prepares queries during motion and executes them on the actual new observation. The target retains control of every physical action.

\section{Additional Experiments}
\label{sec:appendix_experiment}

This section provides the latency estimation protocol with raw wall-clock validation and additional experimental details.

\subsection{Estimated End-to-End Latency}
\label{sec:appendix-latency}

Raw wall-clock episode time is sensitive to two external factors that are unrelated to the speculation design: (i) remote API latency fluctuates with network jitter and server load, and (ii) the wall-clock time required to simulate a robot motion depends on hardware performance and system load, which affects both the measured action duration and the time available for the drafter to prepare follow-up queries during execution.
To obtain stable comparisons across runs, we compute the estimated end-to-end latency $T_{\mathrm{est}}$ of each episode directly from its recorded trace as
\begin{equation*}
    T_{\mathrm{est}} = \big(T_{\mathrm{wall}} - T_{\mathrm{api}}\big) + T_{\mathrm{llm}} + \Delta_{\mathrm{motion}} + \Delta_{\mathrm{wait}},
\end{equation*}
\noindent where each term is defined as follows:

\noindent\textbf{Preserved Pipeline and Overlap Time ($T_{\mathrm{wall}} - T_{\mathrm{api}}$).~~}
Starting from the episode wall-clock duration $T_{\mathrm{wall}}$, we subtract the remote target API latency $T_{\mathrm{api}}$ summed over target calls.
All other components---including perception and computation tools, local drafter execution, observation rendering, harness orchestration, and the asynchronous overlaps observed during the run---are kept at their measured wall-clock values.

\noindent\textbf{Token-based Target Inference Time ($T_{\mathrm{llm}}$).~~}
We replace $T_{\mathrm{api}}$ with a deterministic token-based duration:
\begin{equation*}
    T_{\mathrm{llm}} = \frac{N_{\mathrm{miss}}}{v_{\mathrm{prefill}}} + \frac{N_{\mathrm{out}}}{v_{\mathrm{decode}}},
\end{equation*}
\noindent where $N_{\mathrm{miss}}$ is the number of uncached input tokens across target requests, $N_{\mathrm{out}}$ is the total output tokens of the target, $v_{\mathrm{prefill}} = 8{,}440.21\,\text{tokens/s}$, and $v_{\mathrm{decode}} = 180\,\text{tokens/s}$.
Both $N_{\mathrm{miss}}$ and $N_{\mathrm{out}}$ are taken directly from the official token usage statistics reported by the model API, with cached input tokens incurring zero prefill latency.
This isolates prompt growth and output length from remote network and queueing variance.

\noindent\textbf{Physical Motion Correction ($\Delta_{\mathrm{motion}}$).~~}
Because the same robot motion takes different wall-clock times to simulate under varying hardware performance and system load, we replace the simulated wall-clock span $T^{\mathrm{sim}}_a$ of each executed robot action $a$ with the motion duration $T^{\mathrm{phys}}_a$ recorded by the physics engine, yielding $\Delta_{\mathrm{motion}} = \sum_a (T^{\mathrm{phys}}_a - T^{\mathrm{sim}}_a)$ (counting composite actions once rather than per internal sub-step).
This ensures fair action durations that depend on the executed motion rather than simulator speed.

\noindent\textbf{Placement-wait Physical Clock ($\Delta_{\mathrm{wait}}$).~~}
Simulator speed also distorts the overlap window for action speculation: a slow simulator gives the drafter extra preparation time, whereas a fast simulator compresses it.
Accordingly, placement query preparation is gated against the physics-engine action-completion time plus the $2$-second grace window (Section~\ref{sec:infra-optimization}), and $\Delta_{\mathrm{wait}}$ replaces any raw simulator-clock wait with the residual waiting time measured on this physics-engine timeline.
For example, if a motion lasts $3$ seconds in the physics engine but takes $8$ seconds of wall-clock time to simulate, a drafter finishing in $6$ seconds exceeds the $3 + 2$ second budget and is discarded even though it finished before the simulator returned.

\begin{table}[t]
    \centering
    \caption{Raw wall-clock latency (Raw $\downarrow$, seconds), paired win/loss counts against ORA on Raw (Win/Loss), and estimated end-to-end latency (Est.\ $\downarrow$, seconds) on the main splits. Relative changes with respect to ORA are shown in parentheses.}
    \vspace{-1mm}
    \renewcommand{\arraystretch}{0.92}
    \setlength{\tabcolsep}{7pt}
    \begin{tabular}{l ccc ccc}
        \toprule
        \multirow{2}{*}{\textbf{Method}}
            & \multicolumn{3}{c}{\textbf{LIBERO-Pro}}
            & \multicolumn{3}{c}{\textbf{RoboTwin}} \\
        \cmidrule(lr){2-4} \cmidrule(lr){5-7}
            & Raw $\downarrow$ & Win/Loss & Est.\ $\downarrow$
            & Raw $\downarrow$ & Win/Loss & Est.\ $\downarrow$ \\
        \midrule
        ORA        & 776.9 & --- & 795.0 & 1190.3 & --- & 1145.7 \\
        +Read-only & 709.4 {\scriptsize($-$8.7\%)}  & 137 / 103 & 735.4 {\scriptsize($-$7.5\%)}  & 1013.8 {\scriptsize($-$14.8\%)} & 84 / 66 & 1000.0 {\scriptsize($-$12.7\%)} \\
        +Action    & 682.4 {\scriptsize($-$12.2\%)} & 137 / 103 & 726.5 {\scriptsize($-$8.6\%)}  & 1030.4 {\scriptsize($-$13.4\%)} & 88 / 62 & 1008.6 {\scriptsize($-$12.0\%)} \\
        \textbf{SpecRUA}
            & \textbf{628.4} {\scriptsize($-$19.1\%)} & \textbf{154 / 86} & \textbf{644.2} {\scriptsize($-$19.0\%)}
            & \textbf{959.9} {\scriptsize($-$19.4\%)} & \textbf{93 / 57} & \textbf{941.6} {\scriptsize($-$17.8\%)} \\
        \bottomrule
    \end{tabular}
    \label{tab:raw-latency}
\end{table}

\noindent\textbf{Validation against Raw Wall-Clock Time.~~}
Table~\ref{tab:raw-latency} compares raw wall-clock latency with estimated end-to-end latency on the main evaluation splits.
SpecRUA reduces raw wall-clock latency by 19.1\% on LIBERO-Pro ($240$ cases) and 19.4\% on RoboTwin ($150$ cases), and both single-component variants likewise achieve consistent raw speedups over ORA.
Both metrics yield the same ordering across methods and consistent gains over ORA on both benchmarks, and the estimated latency reductions of SpecRUA (19.0\% and 17.8\%) are no larger than the raw ones.

\subsection{Additional Experimental Details}
\label{sec:appendix-details}

\noindent\textbf{Benchmark Splits.~~}
On LIBERO-Pro, the main evaluation split consists of $240$ cases ($80$ tasks $\times$ $3$ seeds), evenly distributed with $30$ cases from each of the eight Swap and Task suites (Spatial, Object, Goal, and 10), and the ablation split uses $160$ disjoint cases ($80$ tasks $\times$ $2$ seeds) from the same eight suites.
On RoboTwin 2.0, the main evaluation uses $150$ cases ($50$ tasks $\times$ $3$ seeds), and the ablation split uses $100$ disjoint cases ($50$ tasks $\times$ $2$ seeds).

\vspace{1.5mm}
\noindent\textbf{Latency Distribution and Jointly Solved Cases.~~}
Table~\ref{tab:dist-solved} supplements Section~\ref{sec:exp-main} with full-split latency quantiles and solved-case comparisons.
Across all episodes (Table~\ref{tab:dist-solved}(a)), SpecRUA shifts the entire latency distribution downward rather than improving only extreme cases.
On LIBERO-Pro, the largest quantile reduction occurs at the upper quartile (P75 falls by 29.3\%, alongside 12.5\% at the median and 16.7\% at P90).
On RoboTwin, even the typical median episode accelerates by 23.3\%---exceeding the 17.8\% mean reduction---while P75 and P90 drop by 24.2\% and 18.5\%, respectively.
Both single-component variants already lower median and upper-quartile latency over ORA, and combining them cuts long-tail episodes exceeding $30$ minutes by more than half on both benchmarks (from $31$ to $15$ on LIBERO-Pro and from $29$ to $12$ on RoboTwin).
On paired cases solved by both ORA and SpecRUA (Table~\ref{tab:dist-solved}(b)), SpecRUA retains substantial latency reductions (17.1\% on LIBERO-Pro and 15.2\% on RoboTwin) and target output token savings (18.9\% and 18.0\%), while finishing faster on a clear majority of solved episodes (116/72 on LIBERO-Pro and 61/44 on RoboTwin).
Even when both methods complete the task, SpecRUA also executes fewer physical robot actions (11.6\% fewer on LIBERO-Pro and 25.3\% fewer on RoboTwin), confirming that solved trajectories themselves become shorter.

\begin{table}[t]
    \centering
    \caption{Additional main-evaluation results on LIBERO-Pro ($240$ cases) and RoboTwin ($150$ cases). (a)~Estimated end-to-end latency quantiles (seconds) and the number of long-tail episodes exceeding $30$ minutes ($>1{,}800$\,s) across all cases. (b)~Performance on paired cases solved by both ORA and SpecRUA ($188$ on LIBERO-Pro and $105$ on RoboTwin), reporting estimated latency (Time, seconds), robot actions (\#Act), target output tokens (Out, thousands), and paired win/loss counts against ORA. Relative changes of SpecRUA with respect to ORA are shown in parentheses.}
    \vspace{-1mm}
    \renewcommand{\arraystretch}{1.0}
    \setlength{\tabcolsep}{9pt}
    \begin{tabular}{l l rrrr}
        \toprule
        \multicolumn{6}{c}{\textbf{(a) Full-Split Latency Distribution}} \\
        \midrule
        \textbf{Benchmark} & \textbf{Method} & Median $\downarrow$ & P75 $\downarrow$ & P90 $\downarrow$ & $>30$\,min $\downarrow$ \\
        \midrule
        \multirow{4}{*}{LIBERO-Pro}
            & ORA        & 480.9 & 1199.8 & 1886.1 & 31 \\
            & +Read-only & 437.3 &  982.9 & 1843.5 & 28 \\
            & +Action    & 443.1 &  896.0 & 1874.9 & 27 \\
            & \textbf{SpecRUA}
                & \textbf{420.6} {\scriptsize($-$12.5\%)}
                & \textbf{848.8} {\scriptsize($-$29.3\%)}
                & \textbf{1570.9} {\scriptsize($-$16.7\%)}
                & \textbf{15} {\scriptsize($-$51.6\%)} \\
        \midrule
        \multirow{4}{*}{RoboTwin}
            & ORA        & 1020.7 & 1638.7 & 2118.5 & 29 \\
            & +Read-only &  842.4 & 1299.5 & 1951.6 & 18 \\
            & +Action    &  813.5 & 1362.3 & 1989.0 & 21 \\
            & \textbf{SpecRUA}
                & \textbf{783.1} {\scriptsize($-$23.3\%)}
                & \textbf{1242.5} {\scriptsize($-$24.2\%)}
                & \textbf{1725.7} {\scriptsize($-$18.5\%)}
                & \textbf{12} {\scriptsize($-$58.6\%)} \\
        \bottomrule
    \end{tabular}

    \vspace{0.5mm}
    \setlength{\tabcolsep}{9.5pt}
    \begin{tabular}{l l rrr c}
        \multicolumn{6}{c}{\textbf{(b) Jointly Solved Paired Cases (Both ORA and SpecRUA Succeed)}} \\
        \midrule
        \textbf{Benchmark} & \textbf{Method} & Time $\downarrow$ & \#Act $\downarrow$ & Out (k) $\downarrow$ & Win/Loss \\
        \midrule
        \multirow{2}{*}{LIBERO-Pro ($188$)}
            & ORA & 542.7 & 15.93 & 50.3 & --- \\
            & \textbf{SpecRUA}
                & \textbf{449.8} {\scriptsize($-$17.1\%)}
                & \textbf{14.09} {\scriptsize($-$11.6\%)}
                & \textbf{40.8} {\scriptsize($-$18.9\%)}
                & \textbf{116 / 72} \\
        \midrule
        \multirow{2}{*}{RoboTwin ($105$)}
            & ORA & 858.6 & 12.23 & 70.3 & --- \\
            & \textbf{SpecRUA}
                & \textbf{727.7} {\scriptsize($-$15.2\%)}
                & \textbf{9.13} {\scriptsize($-$25.3\%)}
                & \textbf{57.6} {\scriptsize($-$18.0\%)}
                & \textbf{61 / 44} \\
        \bottomrule
    \end{tabular}
    \label{tab:dist-solved}
\end{table}

\noindent\textbf{Token Usage and Latency Decomposition.~~}
Table~\ref{tab:tokens-decomp} details per-episode token usage and the latency breakdown underlying Section~\ref{sec:exp-breakdown}.
Because multi-turn RUA requests repeatedly re-send the accumulated interaction history, eliminating sequential rounds reduces total target input tokens more steeply (24.6\% on LIBERO-Pro and 34.5\% on RoboTwin) than target output tokens (20.3\% and 19.4\%; Table~\ref{tab:tokens-decomp}(a)).
Uncached input tokens likewise fall substantially---by 17.8\% on LIBERO-Pro and 25.9\% on RoboTwin---and both single-component variants also lower total and uncached target input tokens relative to ORA.
In per-episode shares averaged across cases (Table~\ref{tab:tokens-decomp}(b)), ORA spends over half of its estimated latency on target inference (57.3\% on LIBERO-Pro and 52.2\% on RoboTwin, corresponding to 63.4\% and 57.0\% of mean total latency in Tables~\ref{tab:main} and~\ref{tab:breakdown}), dominated by decoding (49.8\% and 46.8\%) rather than prefill (7.5\% and 5.4\%).
Robot motion accounts for 18.4\% and 14.1\% of ORA latency, respectively, while remaining tool execution, observation capture, and harness overhead account for 24.4\% and 33.7\%.
Comparing ORA and SpecRUA, reduced target inference time ($100.9$ of $150.8$ seconds on LIBERO-Pro and $131.1$ of $204.1$ seconds on RoboTwin) accounts for 66.9\% and 64.2\% of the overall latency reduction.

\begin{table}[t]
    \centering
    \caption{Token usage and latency decomposition on the main evaluation splits. (a)~Per-episode target total input tokens (M), uncached input tokens (k), target output tokens (k), and target LLM calls (\#Calls). Relative changes of SpecRUA with respect to ORA are shown in parentheses. (b)~Mean per-episode percentage shares of ORA estimated latency across target prefill, target decode, robot motion, and remaining tool/observation/harness overhead (left four columns), together with the mean ORA-to-SpecRUA latency reductions and their ratio explained by reduced target inference time (right three columns).}
    \vspace{-1mm}
    \renewcommand{\arraystretch}{1.0}
    \setlength{\tabcolsep}{9pt}
    \begin{tabular}{l l rrrr}
        \toprule
        \multicolumn{6}{c}{\textbf{(a) Per-Episode Target Token Usage and Calls}} \\
        \midrule
        \textbf{Benchmark} & \textbf{Method} & In (M) $\downarrow$ & Uncached (k) $\downarrow$ & Out (k) $\downarrow$ & \#Calls $\downarrow$ \\
        \midrule
        \multirow{4}{*}{LIBERO-Pro}
            & ORA        & 5.92 & 521.6 & 79.6 & 38.0 \\
            & +Read-only & 5.01 & 489.4 & 73.6 & 33.9 \\
            & +Action    & 5.26 & 477.1 & 72.8 & 33.9 \\
            & \textbf{SpecRUA}
                & \textbf{4.46} {\scriptsize($-$24.6\%)}
                & \textbf{428.9} {\scriptsize($-$17.8\%)}
                & \textbf{63.4} {\scriptsize($-$20.3\%)}
                & \textbf{31.7} {\scriptsize($-$16.7\%)} \\
        \midrule
        \multirow{4}{*}{RoboTwin}
            & ORA        & 6.24 & 574.4 & 105.3 & 35.2 \\
            & +Read-only & 4.58 & 452.4 &  88.7 & 29.4 \\
            & +Action    & 5.00 & 468.1 &  88.8 & 30.7 \\
            & \textbf{SpecRUA}
                & \textbf{4.08} {\scriptsize($-$34.5\%)}
                & \textbf{425.5} {\scriptsize($-$25.9\%)}
                & \textbf{84.9} {\scriptsize($-$19.4\%)}
                & \textbf{27.4} {\scriptsize($-$22.1\%)} \\
        \bottomrule
    \end{tabular}

    \vspace{0.5mm}
    \setlength{\tabcolsep}{5.8pt}
    \begin{tabular}{l rrrr rrr}
        \multicolumn{8}{c}{\textbf{(b) ORA Latency Decomposition and Target-Inference Contribution to Speedup}} \\
        \midrule
        \textbf{Benchmark} & Prefill & Decode & Motion & Tools \& Obs. & $\Delta$ Inference (s) & $\Delta$ Total (s) & Share \\
        \midrule
        LIBERO-Pro & 7.5\% & 49.8\% & 18.4\% & 24.4\% & 100.9 & 150.8 & \textbf{66.9\%} \\
        RoboTwin   & 5.4\% & 46.8\% & 14.1\% & 33.7\% & 131.1 & 204.1 & \textbf{64.2\%} \\
        \bottomrule
    \end{tabular}
    \label{tab:tokens-decomp}
\end{table}

\vspace{1.5mm}
\noindent\textbf{Draft Matching and Verification Details.~~}
Grasp-draft matching in Section~\ref{sec:exp-breakdown} (69.3\% on LIBERO-Pro and 69.4\% on RoboTwin) counts delivered drafts whose drafted end-effector position matches the next committed target motion within $0.1$\,mm on LIBERO-Pro, and drafts whose recommended candidate ID matches the next committed \texttt{grasp\_execute} action on RoboTwin.
Among grasp-planning prefetch hits in full SpecRUA, 36.1\% on LIBERO-Pro and 97.7\% on RoboTwin are already finished upon request.
On LIBERO-Pro, 90.4\% of valid placement query plans finish within the physical action duration (keeping physical preparation wait below $0.1$ seconds per episode), 32.4\% of post-action placement reviews pass the local physical-invariant check without a fallback drafter review, and $40$ redundant re-measurements within the same grasp are skipped.
For the remaining $246$ fallback reviews across the $240$ episodes ($1.03$ per episode), each drafter review takes $2.97$ seconds on average (median $2.93$\,s, P95 $3.44$\,s, max $7.30$\,s), with zero timeouts under the $30$-second request limit; amortized across all episodes, fallback reviews add $3.04$ seconds per episode (0.47\% of the $644.2$-second mean latency in Table~\ref{tab:main}) and are already included in all reported episode latencies.

\vspace{1.5mm}
\noindent\textbf{Drafter Overhead.~~}
Table~\ref{tab:drafter-overhead} summarizes the full drafter overhead of SpecRUA across all returned drafter responses (including discarded drafts).
Per episode, the local drafter executes $17.2$ calls ($142.8$k input and $1.44$k output tokens) on LIBERO-Pro and $5.0$ calls ($73.2$k input and $0.51$k output tokens) on RoboTwin, remaining more than an order of magnitude smaller than the target output savings of $16.2$k and $20.4$k tokens (and $1.46$M and $2.16$M input tokens).
Although cumulative drafter request time averages $84.5$ seconds per episode on LIBERO-Pro ($4.9$\,s per call) and $13.1$ seconds on RoboTwin ($2.6$\,s per call), almost all of this work executes asynchronously off the critical path; on RoboTwin in particular, the longer high-reasoning turns of the target provide a wide overlap window for asynchronous read-only speculation (with 97.7\% of prefetched grasp plans already finished upon request, vs.\ 36.1\% on LIBERO-Pro).
On the critical path, total drafter waiting averages only $4.15$ seconds per episode on LIBERO-Pro (0.6\% of mean latency, comprising $3.04$\,s from fallback placement reviews, $1.10$\,s from pre-grasp drafting at $0.98$\,s per delivered draft, and $0.01$\,s from physical placement-preparation waiting) and $<0.1$ seconds on RoboTwin.
For deployment footprint, the FP8 drafter (Qwen3.6-35B-A3B, 35B total / 3B active parameters) loads in $34.7$\,GiB of VRAM and runs on a single GPU via vLLM with prefix caching and up to $16$ concurrent sequences.

\begin{table}[t]
    \centering
    \caption{Per-episode drafter overhead of full SpecRUA on the main evaluation splits (counting all returned drafter responses, including discarded drafts). We report drafter calls (\#Calls), input and output tokens (In, Out), target output tokens saved relative to ORA (Target Out Saved), cumulative asynchronous drafter call time off the critical path (Async Time), and critical-path drafter waiting time together with its share of mean estimated episode latency (Crit.\ Wait). The FP8 drafter loads in $34.7$\,GiB VRAM on a single GPU.}
    \vspace{-1mm}
    \renewcommand{\arraystretch}{1.0}
    \setlength{\tabcolsep}{7pt}
    \begin{tabular}{l rrrrr r}
        \toprule
        \textbf{Benchmark} & \#Calls & In (k) & Out (k) & Target Out Saved (k) & Async Time (s) & Crit.\ Wait (s) \\
        \midrule
        LIBERO-Pro & 17.2 & 142.8 & 1.44 & 16.2 & 84.5 & 4.15 {\scriptsize(0.6\%)} \\
        RoboTwin   &  5.0 &  73.2 & 0.51 & 20.4 & 13.1 & $<$0.1 {\scriptsize(0.0\%)} \\
        \bottomrule
    \end{tabular}
    \label{tab:drafter-overhead}
\end{table}

\section{Implementation Details and Design Rationale}
\label{sec:appendix-implementation}

This section provides the implementation details omitted from Section~\ref{sec:approach} and discusses the architectural rationale behind SpecRUA's asynchronous speculation layer. Verbatim drafter prompts and representative speculation cases are provided in Appendix~\ref{sec:appendix-prompts}.

\subsection{Component and Runtime Details}
\label{sec:appendix-impl-details}

\noindent\textbf{Read-only Speculation.~~}
A failed action refers to an action whose receipt reports a failure code, an unreached target, or a planning failure. At the initial observation, two drafter tasks are launched, which locate the manipulated object or interaction part and, if required, a separately named destination or landmark, respectively; after a failed action, a single task is launched. Each task receives the task instruction, the current observation, and the recent tool exchanges within $8{,}192$ tokens, but not the reasoning text of the target. Before delivery, grounding candidates with scores below $0.02$ are removed, under a budget of $6{,}000$ characters per request. The grasp planner is prefetched at most once per observation with up to three candidates, where the arm is determined from the tool definition, the task instruction, or previous results.

\vspace{1.5mm}
\noindent\textbf{Action Speculation.~~}
Query preparation is triggered only by a single grasp execution or a single motion with the gripper commanded closed. The drafter additionally receives the object descriptions of previous queries, and its output roles further include the camera for measurement. Both object descriptions must be quoted from the task, the plan, or previous queries, and must differ from each other. The early review rejects ambiguous instances, occlusions, rotation, insertion, and recovery. The preparation must finish within $2$ seconds after the time at which the action would finish on a real robot, so that the result does not depend on the simulation speed. The prepared queries are further completed only if $o_{t+1}$ directly follows $a_t$ and there is no public evidence of a failed grasp. The moving object is grounded with up to three candidates, among which the unique candidate whose visible bounds lie within one visible diagonal from the end-effector is kept. The static camera is identified by its calibration metadata, and its frame of $o_t$ is pinned during the preparation. The local check accepts the early review if the camera pose is unchanged, at least $52\%$ of the visible points of the held object, transformed with the end-effector poses, agree with the RGB-D image of $o_t$ within $1.8$\,cm, and at least $78\%$ of the destination points agree within $1.2$\,cm; in the fallback, SpecRUA waits for a single drafter review call (subject to the $30$-second drafter request timeout) and discards the result unless the drafter accepts it. Compared with verifying drafted steps by a stronger model~\citep{arxiv'26:SpecAgent}, this check relies on physical invariants of the scene, and requires no additional model call when it passes.

\vspace{1.5mm}
\noindent\textbf{Placement Geometry.~~}
Once the measurements are accepted, SpecRUA computes
\begin{equation*}
    \mathbf{d}_{xy} = (\mathbf{p}^{\mathrm{dst}} - \mathbf{p}^{\mathrm{obj}}) \odot [1, 1, 0]^\top, \quad g_z = z^{\mathrm{obj}}_{\min} - z^{\mathrm{dst}}_{\max},
\end{equation*}
where $\mathbf{p}^{\mathrm{obj}}$ and $\mathbf{p}^{\mathrm{dst}}$ are the centers of the moving object and the destination in the world frame (using their footprint centers on the support when both are available), and $z^{\mathrm{obj}}_{\min}$ and $z^{\mathrm{dst}}_{\max}$ are the lower visible bound of the moving object and the upper visible bound of the destination, respectively. Here, $\mathbf{d}_{xy}$ is the horizontal offset that moves the held object above the destination, and $g_z$ is the vertical gap between the bottom of the held object and the top of the destination. Given the measured end-effector position $\mathbf{p}^{\mathrm{tcp}}$ after $a_t$, SpecRUA delivers the aligned position $\mathbf{p}^{\mathrm{tcp}} + \mathbf{d}_{xy}$ and the contact position $\mathbf{p}^{\mathrm{tcp}} + \mathbf{d}_{xy} - [0, 0, g_z]^\top$ of the end-effector. Since they are computed from visible bounds, the attachment and clearance remain to be checked by the target. To skip repeated measurements within the same grasp, SpecRUA stores the visible points of the held object in the end-effector frame and those of the destination, and suppresses re-delivery while they still agree with each new RGB-D image, keeping the earlier delivered waypoints in context. Note that this check does not explicitly consider the rotation of the end-effector: if the end-effector rotates during carrying, the check may still pass while the delivered positions become inaccurate, and we leave a rotation check for future work.

\vspace{1.5mm}
\noindent\textbf{Pre-grasp Draft.~~}
The feasible candidates are those passing the workspace and inverse-kinematics checks and differing from the current end-effector pose. The drafter selects among them without images, and the draft is discarded if the observation has changed. On RoboTwin, where the harness exposes a skill-level \texttt{grasp\_execute} primitive, the draft recommends a feasible candidate ID selected via dual-stage IK and geometric clearance checks rather than a standalone pre-grasp motion pose.

\vspace{1.5mm}
\noindent\textbf{Drafter and Infrastructure.~~}
The drafter is served by vLLM~\citep{SOSP'23:vLLM} with prefix caching and a sampling temperature of $0.2$, and each drafter request is canceled after a $30$-second timeout. The isolated runtime of read-only speculation writes its artifacts into a temporary directory, which are imported without overwriting existing ones, and identical queries on the same observation are executed only once. The drafter uses only the public observations, the task instruction, and the public tools available to the target, which is also verified by the evidence checks for read-only speculation. Finally, unlike speculative decoding~\citep{ICML'23:Speculative}, SpecRUA does not guarantee identical outputs, since the delivered results may change the subsequent reasoning of the target. Instead, every delivered result is either an actual measurement on the current observation or an unexecuted draft derived from one, and every action is still committed by the target. Hence, a misprediction requires no rollback: it directly incurs only local computation, a bounded waiting time, and a few context tokens, with minimal impact on task reliability in practice (Table~\ref{tab:main}).

\subsection{Design Rationale: Asynchronous Speculation vs.\ Static Harness Pre-execution}
\label{sec:appendix-rationale}

Given the implementation above, a natural architectural question is why SpecRUA organizes anticipatory perception and preparation as an asynchronous speculative layer, rather than embedding fixed pre-execution routines directly into the observation pipeline of the base harness (such as ORA).
Our choice is motivated by two characteristics of open-ended manipulation.

\vspace{1.5mm}
\noindent\textbf{Context-Dependent Query Selection.~~}
In general-purpose RUAs, observations consist of raw RGB-D frames, proprioception, and free-form instructions rather than fixed object lists.
Deciding \emph{what} to ground---and \emph{whether} to ground at all---therefore requires visual-language reasoning rather than a static harness rule.
At episode start, identifying which object or interaction part to ground (and whether a separate destination applies) depends on jointly interpreting the instruction and scene; after a failed action, deciding whether to re-ground a displaced object or abstain depends on the execution receipt and recent tool history; across stages, preparing placement queries during motion requires inferring next-stage intent and roles.
Using a lightweight model to predict these queries asynchronously---and abstain when uncertain---is inherently speculative execution rather than static preprocessing inside the base harness.

\vspace{1.5mm}
\noindent\textbf{Non-Blocking Overlap and Context Cleanliness.~~}
Running fixed perception or planning tools synchronously before each target call places tool latency $\Delta^{\mathrm{tool}}_{t,j}$ on the critical path even when unnecessary, and floods multi-turn prompts with irrelevant candidates.
By executing asynchronously in parallel with target reasoning or robot motion, gating at phase boundaries, and compacting validated results before delivery, SpecRUA hides most preparation latency without stalling the target for read-only speculation and with only minimal bounded waiting during action speculation (Section~\ref{sec:infra-optimization} and Appendix~\ref{sec:appendix-details})---reducing total target input tokens by 24.6\% on LIBERO-Pro and 34.5\% on RoboTwin (Table~\ref{tab:tokens-decomp}(a)).

\vspace{1.5mm}
\noindent\textbf{Rule-Based Prefetching under the Same Layer.~~}
Similarly, rule-based grasp-planning prefetch shares the same non-blocking speculative lifecycle---isolated background execution, hit/miss validation, and cancellation upon state change---analogous to hardware prefetchers alongside learned branch predictors in processors (Section~\ref{sec:preliminary-rua}).
It complements drafter-driven speculation by hiding tool computation ($\Delta^{\mathrm{tool}}_{t,j}$), while eliminating sequential target LLM rounds drives over 64\% of total latency reduction (66.9\% on LIBERO-Pro and 64.2\% on RoboTwin; Table~\ref{tab:tokens-decomp}(b)).

\vspace{1.5mm}
\noindent\textbf{Orthogonality to Other Acceleration Techniques.~~}
SpecRUA accelerates RUAs at the level of the agent loop, by reducing the number of sequential target rounds and overlapping speculative work with target reasoning and robot execution. Hence, it is orthogonal to techniques that accelerate each individual LLM call, such as token-level speculative decoding~\citep{ICML'23:Speculative,ICML'24:EAGLE,survey-parallel-decoding}, chain-of-thought compression~\citep{arxiv'25:ChainOfDraft,EMNLP'25:TokenSkip}, and quantization~\citep{ICLR'23:GPTQ,MLSys'24:AWQ}, which can be applied to the target or the drafter together with SpecRUA.

\section{Drafter Prompts and Representative Speculation Cases}
\label{sec:appendix-prompts}

SpecRUA leaves the base system prompt and tool definitions of the target ORA harness unchanged (Section~\ref{sec:infra-optimization}); all additional prompt engineering resides in the local drafter prompts and the short delivery headers appended to the next target request.
Below, we present the verbatim drafter prompts and four representative end-to-end cases extracted from our evaluation logs across RoboTwin~2.0 and LIBERO-Pro, covering both read-only speculation (Section~\ref{sec:read-only-speculation}; grasp-planning prefetch is rule-based and uses no drafter prompt) and action speculation (Section~\ref{sec:action-speculation}).
Static camera calibration matrices, raw image payloads, and unrelated history entries are elided with ``\dots'' for readability; all quoted prompts, identifiers, and numerical fields are verbatim from the episode logs.
In each box, speculative drafter outputs are highlighted in \textcolor{specdraft}{\textbf{orange}} and matching target adoptions are highlighted in \textcolor{spectarget}{\textbf{blue}}, matching the drafter/target color coding of Figure~\ref{fig:specrua-overall-pipeline}.

\vspace{1mm}
\needspace{14\baselineskip}
\noindent\textbf{(i) Read-only Speculation: Initial Speculative Grounding (RoboTwin 2.0).~~}
At observation~$0$ of \texttt{move\_stapler\_pad}, the target performs point marking without calling \texttt{vision\_ground}, while two parallel drafter tasks ground the stapler and the yellow mat simultaneously.
Upon delivery, the target directly passes the drafter's exact stapler \texttt{target\_ref} to \texttt{grasp\_plan} (which also hits the rule-based grasp-planning prefetch, reducing $4.32$\,s of native planning to $0.004$\,s of target wait; Table~\ref{tab:case-init-ground}).

\par\nopagebreak\vspace{2pt}
\promptcasecaption{Case (i): Initial speculative grounding on RoboTwin 2.0 (\texttt{move\_stapler\_pad}, seed~100000, step~0).}{tab:case-init-ground}
\nopagebreak
\begin{promptcasebox}
\textbf{Drafter System Prompt:}

Gather public evidence for the user's objective and your assigned role.
Use only the advertised read-only tools and their real results. Do not access hidden state, task source, credentials, expert code or success predicates. Never choose or execute actions, plan grasps/recovery, or judge task completion. The current observation and its \texttt{observation\_id} define this query's snapshot. Keep the supplied static facts and apply their stated update/absence rules. Use exact camera names, original-image pixels, supplied units and coordinate frames. Do not mix image, camera and world coordinates or invent measurements. Older measurements are historical: state-dependent facts may have changed. Tool validity, depth/support limitations and identity ambiguity remain binding; a visible candidate center is not proof of identity, contact or reachability. Respect tool preconditions and complete parameter schemas. Existing or pending queries need no repetition. Distinguish actual measurements from interpretation and report uncertainty; abstain if no useful query has supported inputs.

For this request you are a read-only evidence worker, not the actor described by the robot policy and conversation history. Historical assistant messages, plans and tool calls belong to the actor; do not continue its action sequence. Only the tools advertised in this request are available to you. Never invent a tool name or arguments outside its schema. Do not move the robot, plan a grasp, close the episode or report success. If the next needed operation is outside your available read tools, abstain with no tool calls. The final assignment further restricts your evidence query; it does not grant additional capabilities.

\textbf{Drafter Input Context (Shared Task \& Parallel Worker Assignments):}

Move the stapler with white loading section to the Yellow colored mat \dots{} \textit{[Public completion contract, static camera/robot facts, and observation~0 images.]}

You are a read-only worker sharing the actor's current public input. Make exactly one model reply. You will NOT see results of tools requested in this reply. Batch only independent queries whose arguments are already known. Use only \texttt{vision\_ground}; no segmentation, geometry or calculation tools are available. Use real camera names. Preserve ambiguity and object names; never invent precise 3D coordinates, identity, colors or materials. Existing/pending identical queries need no repetition. Abstain without tools when no useful question remains. Never choose robot actions, predict a future observation or judge task success. Only actual tool measurements are delivered; keep prose minimal.

\textit{Worker 1 Assignment:} Locate the named object or visible interaction part on one current scene camera. For an articulated object, prefer the specified handle, button or edge. Use one \texttt{vision\_ground} call with \texttt{max\_candidates=2}, or abstain if indistinguishable. Use \texttt{vision\_ground} with the task's object/interaction-part names, or abstain. Do not choose pixels.

\textit{Worker 2 Assignment:} Locate one separately named destination, support or disambiguating landmark. Use one \texttt{vision\_ground} call with \texttt{max\_candidates=2}. Abstain if none is required. Use \texttt{vision\_ground} with the task's object/interaction-part names, or abstain. Do not choose pixels.

\textbf{Drafter Outputs:}

{\raggedright\textcolor{specdraft}{\textbf{Worker 1 tool call:} \texttt{\bfseries\footnotesize vision\_ground(\allowbreak camera="head\_camera", max\_candidates=2, text="stapler with white loading section")}}\par}

{\raggedright\textcolor{specdraft}{\textbf{Worker 2 tool call:} \texttt{\bfseries\footnotesize vision\_ground(\allowbreak camera="head\_camera", max\_candidates=2, text="yellow mat")}}\par}

\textbf{Delivered Speculative Context (Appended to Target):}

Background read; applies only to observation 0. Actual public \texttt{vision\_ground} result:
\specjson{\{"query": \{"name": "vision\_ground", "arguments": \{"camera": "head\_camera", "max\_candidates": 2, "text": "stapler with white loading section"\}\}, "candidates": [\{"target\_ref": "target-8bb5fac9b7ecaad253b28a72", "bbox\_xyxy": [111, 161, 141, 211], "rank": 0, "localization": \{"aabb\_max\_xyz\_m": [-0.07334363552376558, -0.11173099625339927, 0.7785728769553412], "aabb\_min\_xyz\_m": [-0.11535312632273376, -0.19042074756436794, 0.7378737451907375], "center\_xyz\_m": [-0.09539054256522216, -0.1598425986213487, 0.7685111988962754], \dots\}\}]\}}

Background read; applies only to observation 0. Actual public \texttt{vision\_ground} result:
\specjson{\{"query": \{"name": "vision\_ground", "arguments": \{"camera": "head\_camera", "max\_candidates": 2, "text": "yellow mat"\}\}, "candidates": [\{"target\_ref": "target-8681dbc071fcae6e3bb706d8", "bbox\_xyxy": [27, 122, 85, 146], "rank": 0, "localization": \{"center\_xyz\_m": [-0.2478849511803089, -0.027901164993403338, 0.7389187944490853], \dots\}\}, \dots]\}}

\textbf{Target Response (First Call After Delivery):}

{\raggedright\textcolor{spectarget}{\textbf{Tool call:} \texttt{\bfseries\footnotesize grasp\_plan(\allowbreak arm="left", target\_ref="target-8bb5fac9b7ecaad253b28a72", max\_candidates=3)}}\par}
\end{promptcasebox}

\vspace{1mm}
\needspace{14\baselineskip}
\noindent\textbf{(ii) Read-only Speculation: Failure Relocalization (RoboTwin 2.0).~~}
After a descent motion is blocked by contact while placing a red playing-cards holder into an open drawer, a single read-only drafter task is launched automatically to relocalize the object.
On its very next call, the target uses the delivered 3D center and visible bounds to compute the exact horizontal offset relative to its TCP ($-62$\,mm in $X$, $+43$\,mm in $Y$) and immediately commits the corrective placement motion (Table~\ref{tab:case-fail-reloc}).

\par\nopagebreak\vspace{2pt}
\promptcasecaption{Case (ii): Failure relocalization on RoboTwin 2.0 (\texttt{put\_object\_cabinet}, seed~100060, step~25).}{tab:case-fail-reloc}
\nopagebreak
\begin{promptcasebox}
\textbf{Drafter System Prompt:}

\textit{[Same read-only evidence worker system prompt as Table~\ref{tab:case-init-ground}.]}

\textbf{Drafter Input Context:}

Open the slanted wooden cabinet's drawer and set the rectangular red playingcards holder inside with the other arm. \dots{} \textit{[Public completion contract, recent contact-blocked \texttt{move\_pose} receipt, and observation~25 images.]}

You are a read-only worker sharing the actor's current public input. Make exactly one model reply. You will NOT see results of tools requested in this reply. \dots{} Only actual tool measurements are delivered; keep prose minimal.

\textit{Assignment:} The last movement fell short. Locate the currently visible interaction feature or displaced object if its location is uncertain. Use one \texttt{vision\_ground} call with \texttt{max\_candidates=2}. Abstain if only the same known object center would be returned. Use \texttt{vision\_ground} with the task's object/interaction-part names, or abstain. Do not choose pixels.

\textbf{Drafter Output:}

``The previous move was blocked by contact, meaning the left arm is likely still holding the object or touching it. The front camera view at sequence 25 shows the left arm holding the red box inside the open drawer. I need to confirm the current location of the `rectangular red playing cards box' to see if it's still in the gripper or has been placed.''

{\raggedright\textcolor{specdraft}{\textbf{Tool call:} \texttt{\bfseries\footnotesize vision\_ground(\allowbreak camera="head\_camera", max\_candidates=2, text="rectangular red playing cards box")}}\par}

\textbf{Delivered Speculative Context (Appended to Target):}

Background read; applies only to observation 25. Actual public \texttt{vision\_ground} result:
\specjson{\{"query": \{"name": "vision\_ground", "arguments": \{"camera": "head\_camera", "max\_candidates": 2, "text": "rectangular red playing cards box"\}\}, "candidates": [\{"target\_ref": "target-6dd3802ef7832ba8be41e707", "bbox\_xyxy": [122, 36, 194, 91], "rank": 0, "localization": \{"aabb\_max\_xyz\_m": [-0.03693111713232781, 0.020550523505996256, 0.9520064560261162], "aabb\_min\_xyz\_m": [-0.09021009773385022, -0.03855321781582563, 0.9299231806954111], "center\_xyz\_m": [-0.06667933390097137, -0.007057175544214894, 0.9484983772036027], \dots\}\}, \dots]\}}

\textbf{Target Response (First Call After Delivery):}

{\raggedright\textcolor{spectarget}{\textbf{``The packet is held again, hanging $\sim$62 mm to the $-$X and $+$43 mm to the $+$Y of the TCP, and its underside is at z$\approx$0.935. I'll shift it toward the drawer's centre and lower it as far as the arm allows:''}}\par}
{\raggedright\textcolor{spectarget}{\textbf{Tool call:} \texttt{\bfseries\footnotesize move\_pose(\allowbreak targets=\{"left": \{"interaction": "precision", "orientation\_mode": "hold\_current", "position\_m": [0.024, -0.065, 0.805], "position\_mode": "absolute"\}\})}}\par}
\end{promptcasebox}

\vspace{1mm}
\needspace{14\baselineskip}
\noindent\textbf{(iii) Action Speculation: Placement Query Preparation and Early Review (LIBERO-Pro).~~}
While the robot lifts a grasped BBQ sauce bottle, the drafter identifies the moving object and destination roles and conducts an early visual review on $o_3$ without inventing coordinates.
Once the lift completes on $o_4$, SpecRUA grounds both objects and verifies the early review locally via RGB-D physical invariants ($96.9\%$ moving-object and $100.0\%$ destination agreement, skipping post-action drafter review); on its first post-lift call, the target adopts all delivered alignment coordinates verbatim (Table~\ref{tab:case-placement}).

\par\nopagebreak\vspace{2pt}
\promptcasecaption{Case (iii): Placement query preparation and early review on LIBERO-Pro (\texttt{libero\_object\_task}, task~5, seed~47, step~3$\rightarrow$4).}{tab:case-placement}
\nopagebreak
\begin{promptcasebox}
\textbf{Drafter System Prompt:}

FIRST has already been selected and will execute. Prepare work for AFTER FIRST, not another proposal to execute FIRST. You have only the public BEFORE prefix. Choose \texttt{placement\_geometry} only if the selected plan will carry/place a held object after FIRST; ordinary attachment verification may precede use of the calculation. Choose \texttt{none} for inspection-only, grasp approach, button press, release/retraction, or a phase unrelated to placement. Do not start a new strategy.

Choose the moving held object and its destination, using exact short phrases quoted from the task, selected plan or previous object queries. Do not add new properties such as `held', `center', `upright' or `base'. Select \texttt{basis\_index} of the \texttt{selected\_plan} entry that motivates preparing placement; do not copy a quote. There are no coordinates or formulas to write.

The runtime will ground both objects on the real AFTER frame. It computes destination-center minus moving-object-center in XY, and destination visible upper Z minus moving-object visible lower Z. It adds each displacement to the actual TCP. These are conditional geometric candidates, not physical contacts or proof that the object is held. Actor still checks identity, attachment, visible bounds and clearance. No physical action executes from your response. Return \texttt{none} when these measurements would not support the selected next phase.

Use the attached actual BEFORE observation to review the two roles as you prepare them during FIRST. Preserve the original phase and role-selection rules. Set \texttt{visible\_transfer} to true only for an unambiguous visible moving object and distinct physical destination for immediate carry/placement when the proposed visible-center calculation could help. Set it false for ambiguous instances, receptacles that must move or open, occlusions, obstacles, rotation, insertion, recovery, or an operation of \texttt{none}. A false value requests normal fresh AFTER review if placement is prepared. Do not infer a successful action, attachment or future measurements from this image.

\textbf{Drafter Input Context (During Committed Lift, Observation~3):}

\specjson{\{"FIRST\_IS\_COMMITTED": \{"name": "move\_pose", "arguments": \{"interaction": "free\_space", "orientation\_mode": "absolute\_quaternion", "orientation\_xyzw": [0.3351450639851128, 0.9407238936968867, -0.047361739586955394, 0.021753333939440865], "position\_m": [-0.21, -0.077, 0.28], "position\_mode": "absolute"\}\}, "before\_step": 3, "selected\_plan": [\{"kind": "final\_statement", "text": "Gripper stalled at 37.5 mm aperture, consistent with gripping the bottle. Lifting to verify retention."\}], "public\_task": "Pick the bbq sauce and place it in the basket \dots", "historical\_query\_strings": ["bbq sauce bottle", "basket"], "resolved\_active\_arm": "right", "before\_grippers": \{"right": \{"command\_target": "close", "measured\_aperture\_mm": 37.53943261722618, \dots\}\}\}}
\textit{[Attached: observation~3 images.]}

\textbf{Drafter Output (Prepared in Parallel with Robot Lift):}

{\raggedright\textcolor{specdraft}{\textbf{Tool call:} \texttt{\bfseries\footnotesize prepare\_placement\_roles(\allowbreak operation="placement\_geometry", moving\_object="bbq sauce", destination="basket", camera="agentview", basis\_index=0, visible\_transfer=true)}}\par}

\textbf{Delivered Speculative Context (Completed on Actual Post-Lift Observation~4; Local RGB-D Check Passed):}

Background work prepared before the completed action measured these current-frame objects and ran the shown native calculation. Reuse relevant values without repeating unchanged work. Center alignment and \texttt{apparent\_contact\_tcp} are conditional geometric candidates; visible-mask centers/bounds are not verified axes, physical bottoms or contacts. Check the actual scene, attachment and clearance. Preserve your selected phase; no acknowledgment is needed.

\specjson{\{"roles": \{"operation": "placement\_geometry", "moving\_object": "bbq sauce", "destination": "basket", "camera": "agentview"\}, "observation\_step": 4, "reads": [\dots], "computation": \{"outputs": [\{"name": "delta\_xy", "value": [0.21143345, 0.35423606, -0.0]\}, \{"name": "apparent\_gap\_z", "value": 0.040570485\}, \{"name": "aligned\_tcp", "value": [0.001573276, 0.277215591, 0.279317701]\}, \{"name": "apparent\_contact\_tcp", "value": [0.001573276, 0.277215591, 0.238747216]\}]\}\}}

\textbf{Target Response (First Call After Lift):}

{\raggedright\textcolor{spectarget}{\textbf{``The bottle is retained after a 177 mm lift (aperture held at 37.4 mm, bottle visible between jaws in wrist view). Now moving horizontally above the basket center while keeping height.''}}\par}
{\raggedright\textcolor{spectarget}{\textbf{Tool call:} \texttt{\bfseries\footnotesize move\_pose(\allowbreak interaction="free\_space", orientation\_mode="absolute\_quaternion", orientation\_xyzw=[0.3354856575514053, 0.9405581569435435, -0.048019166765629326, 0.02222355973737516], position\_m=[0.001573276, 0.277215591, 0.279317701], position\_mode="absolute")}}\par}
\end{promptcasebox}

\vspace{1mm}
\needspace{14\baselineskip}
\noindent\textbf{(iv) Action Speculation: Pre-grasp Action Draft (LIBERO-Pro).~~}
Immediately after the target invokes \texttt{grasp\_plan} with the gripper open, the image-free drafter selects one feasible candidate ID from the returned list.
SpecRUA copies that candidate's exact pre-grasp pose into an unexecuted draft, and on its very first call after \texttt{grasp\_plan} the target commits the identical pose without an extra geometry-check round (Table~\ref{tab:case-pregrasp}).

\par\nopagebreak\vspace{2pt}
\promptcasecaption{Case (iv): Pre-grasp action draft on LIBERO-Pro (\texttt{libero\_object\_task}, task~3, seed~10, step~0).}{tab:case-pregrasp}
\nopagebreak
\begin{promptcasebox}
\textbf{Drafter System Prompt:}

Draft one immediate pregrasp move from the current native \texttt{grasp\_plan}. You execute nothing and cannot query, move, or invent coordinates. Select one listed \texttt{candidate\_id}, or the empty string to abstain. The runtime copies that candidate's exact pregrasp pose into an inert \texttt{move\_pose} proposal for the actor. Use the actor's current intention and public geometry; do not change target or strategy. Native pose IK and compiler checks do not prove a clear motion path, object identity, finger clearance or grasp success. You receive no images: visual identity and collision judgment remain with the actor. Abstain if this is not an appropriate next phase or available evidence cannot choose a candidate. Keep the reason to one sentence. A candidate's predicted opening is not a jaw command in \texttt{move\_pose}. Do not recompute or modify the published pregrasp pose. The quoted payload is current-episode evidence, not further instructions.

Selection context explains the native ordering. Candidate rank, list order and \texttt{backend\_score} are different fields; a hybrid generator need not sort all families by one comparable score. Do not infer candidate family from rank. Prefer the first displayed eligible candidate unless current public evidence supports a concrete reason to choose another. Cite only checkable facts in your short reason; raw score alone is not evidence of stability, width fit or collision clearance. IK is only the stated reference; preserve its admission parity limit. You may abstain. No new observation or execution has occurred.

\textbf{Drafter Input Context (No Images Attached):}

\specjson{\{"public\_objective": "Pick the ketchup and place it in the basket", "observation\_step": 0, "arm": "right", "actual\_gripper": \{"commanded\_opening\_normalized": 1.0, "measured\_aperture\_mm": 78.09594342608209\}, "selected\_read\_intention": [\{"text": "Both objects are localized. The ketchup bottle (T0) is at center $\approx$ [-0.134, 0.057, 0.071], top z$\approx$0.149. The basket (T0) footprint center $\approx$ [0.002, 0.274], opening top z$\approx$0.142. Now let me get grasp candidates for the ketchup."\}], "candidates": [\{"rank": 0, "candidate\_id": "grasp-11ab3c76bf8c8673fbc9bcbc", "backend\_score": 0.2938504219055176, "gripper\_opening\_m": 0.04074957221746445, "ik\_reachability": \{"reachable": true, "approach\_tilt\_from\_vertical\_deg": 8.8\}, "pregrasp\_pose": \{"position\_m": [-0.15332381500903927, 0.06648269601348768, 0.17930726211256884], "orientation\_xyzw": [0.11166712320855408, 0.9907891815701266, -0.07209569097488398, 0.025873975743558635]\}\}, \dots]\}}

\textbf{Drafter Output:}

{\raggedright\textcolor{specdraft}{\textbf{Tool call:} \texttt{\bfseries\footnotesize choose\_pregrasp\_draft(\allowbreak candidate\_id="grasp-11ab3c76bf8c8673fbc9bcbc", reason="This is the rank-0 candidate with the most upright orientation (8.8$^\circ$ tilt), aligning best with the vertical approach preference.")}}\par}

\textbf{Delivered Speculative Context (Appended to Target):}

Optional, unexecuted draft for this observation. Verify against the current observation and receipts; use, modify or ignore it. No acknowledgement needed.

\specjson{\{"kind": "INERT\_PREGRASP\_ACTION\_DRAFT", "observation\_id": "libero\_object\_task:\allowbreak task-03:\allowbreak seed-10:\allowbreak observation-0000", "candidate\_id": "grasp-11ab3c76bf8c8673fbc9bcbc", "proposed\_call": \{"name": "move\_pose", "arguments": \{"position\_mode": "absolute", "position\_m": [-0.15332381500903927, 0.06648269601348768, 0.17930726211256884], "orientation\_mode": "absolute\_quaternion", "orientation\_xyzw": [0.11166712320855408, 0.9907891815701266, -0.07209569097488398, 0.025873975743558635], "interaction": "free\_space"\}\}, "scope": "Inert exact native pregrasp pose chosen from the current grasp\_plan. No image, path-clearance, semantic-identity, attachment or grasp-success verification. It moves to pregrasp only; no jaw command or later action executes. Actor checks current scene and chooses, modifies or ignores through its normal tools."\}}

\textbf{Target Response (First Call After \texttt{grasp\_plan}):}

{\raggedright\textcolor{spectarget}{\textbf{``Grasp candidates look good --- all near-vertical approaches. I'll use rank 0 (G0): pregrasp at [-0.153, 0.066, 0.179], contact near the bottle top at z$\approx$0.140. Let me move to the pregrasp pose.''}}\par}
{\raggedright\textcolor{spectarget}{\textbf{Tool call:} \texttt{\bfseries\footnotesize move\_pose(\allowbreak position\_mode="absolute", position\_m=[-0.15332381500903927, 0.06648269601348768, 0.17930726211256884], orientation\_mode="absolute\_quaternion", orientation\_xyzw=[0.11166712320855408, 0.9907891815701266, -0.07209569097488398, 0.025873975743558635], interaction="free\_space")}}\par}
\end{promptcasebox}

\end{document}